# Large language models as knowledge-guided optimizers for interpretable small-sample tabular learning

Xinzhe Peng[1], Jielin Li[1], Kun Feng[1], Mengyuan Zhao, Ph.D.[2], Jijun Tang, Ph.D.[1], Xueying Zhan, Ph.D.[1,*], Zhao Li, Ph.D.[1,*]

[1] Faculty of Computer Science and Artificial Intelligence, Shenzhen University of Advanced Technology, Gongchang Rd., Guangming, Shenzhen, China, 518107

[2] School of Artificial Intelligence, Hebei University of Technology, Tianjin, China, 300401

* Corresponding Authors: zhanxueying@suat-sz.edu.cn, lizhao@suat-sz.edu.cn

## Abstract

Learning reliable predictive models from limited tabular data remains challenging, particularly in biomedicine. Whereas conventional algorithms rely primarily on empirical observations, large language models (LLMs) possess extensive pretrained domain knowledge. Here we present MetaFit, an agentic learning framework that integrates pretrained knowledge with empirical evidence to construct and optimize decision trees. MetaFit elicits domain knowledge from task metadata and iteratively refines trees through empirical feedback, yielding interpretable models requiring no LLM at inference. Across nine classification tasks, MetaFit improves macro-F1 by 8.0% on average with 60–100 labelled samples and outperforms XGBoost by 3.5% using 40% fewer samples. Replacing a 4-billion-parameter LLM with a 1.6-trillion-parameter model improves performance by 16.2%. We further introduce TreeDiff for decomposing empirical risk differences between trees and release both methods as an open-source Python library. MetaFit offers a complementary learning paradigm for scientific domains where labelled data are scarce and interpretability is essential.

# Main

Learning predictive relationships from small datasets is central to many areas of scientific discovery. Biomedical research exemplifies this challenge, as tabular datasets comprising clinical, laboratory and molecular measurements are often limited in sample size[1-8]. Little et al. investigated Parkinson’s disease detection using voice measurements from only 31 individuals[5], Golub et al. developed a molecular classifier for acute leukaemia using 72 patients[6], and Singh et al. analyzed 102 prostate tissue samples to distinguish cancerous from normal tissue using gene-expression profiles[7]. High costs of clinical and experimental data collection, limited patient recruitment, scarce samples from patients with rare diseases, and data-access restrictions all contribute to small dataset sizes[2,4-8]. Such small-sample settings provide limited statistical evidence for learning reliable predictive relationships. The resulting uncertainty in model fitting and performance estimation increases the risk of overfitting and makes reliable model selection much more difficult.

Clinical and molecular measurements are interpreted in the context of physiological processes, disease mechanisms and established scientific knowledge, rather than from their numerical values alone. Large language models (LLMs), pretrained on extensive text corpora, can draw on associations described in the scientific literature when considering a new prediction task[9-13]. Their ability to use such information alongside a small number of examples provides an additional source of knowledge for biomedical prediction when study samples are limited[10].

Recent studies have begun to explore the use of pretrained language models for biomedical tabular prediction with limited data[9,11-13]. Li et al. proposed CancerGPT, which reformulates limited drug-pair observations as natural-language inputs for drug-synergy prediction in rare cancer tissues[9], whereas Hegselmann et al. introduced TabLLM, which serializes tabular records into text and adapts pretrained language models for few-shot tabular classification[11]. These studies demonstrate the value of pretrained language models for prediction with limited data. However, they rely on language-model-based predictors for which the computational efficiency and the difficulty of interpreting their prediction[14] are yet to be addressed.

The limited interpretability of black-box machine-learning models remains a major concern in biomedical research[15-17]. Tree-based ensemble methods, such as gradient-boosted decision trees (GBDTs)[18] and random forests[19], have achieved strong predictive performance across various tasks. However, their ensemble structures make the underlying decision-making processes difficult to interpret directly[20]. More recently, transformer-based tabular foundation models, such as TabPFN[21], have demonstrated strong predictive performance, yet their complex neural architectures similarly lack intrinsic interpretability. Although post-hoc explanation methods, such as SHAP[22] and LIME[23], provide insights into feature contributions to model predictions, they do not provide the same direct access to decision rules as intrinsically interpretable models[15]. In contrast, a single decision tree expresses predictions through explicit conditions on input variables, allowing researchers to trace individual decisions and examine the learned rules in the context of domain knowledge.

Decision trees have long been used in biomedical research, where explicit prediction rules facilitate the examination of relationships between measured variables and predicted outcomes[17,24,25]. However, conventional tree-induction methods often rely on statistical evidence from the training data to determine splitting variables and thresholds. When samples are limited, individual splits can be supported by very few observations, making the learned decision rules sensitive to sampling variation. This raises a central question: can semantic information acquired during LLM pretraining improve the learning of explicit, task-specific decision rules when only limited samples are available?

We therefore propose MetaFit, a metadata-guided agentic framework for few-shot tabular data learning in which an LLM guides the construction of a task-specific decision tree (**Fig. 1a**). Drawing on task-level metadata and the available observations, MetaFit explores candidate tree structures with the prior knowledge of LLMs and their numerical reasoning abilities. When development data are particularly limited, the LLM directly updates the decision tree by specifying numerical split thresholds; with more available observations, differential evolution[26] optimizes these thresholds within intervals proposed by the LLM (**Fig. 1c**). Inspired by recent works in LLM self-optimization[27-29], we also develop an optimization framework that iteratively optimizes the LLM’s proposal: prediction outcomes and decision paths are subsequently returned to the LLM as natural-language feedback at each update, enabling iterative refinement of the tree structure (**Fig. 1b, c**). The resulting tree operates independently of the LLM at inference time, retaining the computational efficiency and explicit decision structure of a conventional decision tree.

Across nine tabular classification tasks under small-sample settings[30-41], MetaFit substantially outperforms conventional decision-tree algorithms[42-45] and recent LLM-based approaches[12,13] in macro-F1 scores, with an average improvement of 8.0% across the evaluated data budgets. Together with the ablation results, these findings support the value of task-level semantic information and iterative feedback for improving decision-tree learning when only limited observations are available, as performance drops by 6.4% when both components are removed.

Predictive performance alone does not reveal where the predictions of different decision trees diverge or how these differences contribute to their overall performance. To enable such analysis, we further introduce **TreeDiff**, a quantitative framework for comparing the predictive behaviour of decision trees at the leaf level. TreeDiff measures regret[46] over sample regions shared by pairs of leaves and summarizes these comparisons in a matrix, allowing differences between the decision paths of two trees to be localized and quantified. Applied to **MetaFit**, TreeDiff reveals where LLM-guided learning changes predictive decisions relative to conventional tree-learning algorithms, complementing performance-based evaluation with structural analysis of the learned decision rules.

We further contribute to the community by releasing an open-source Python library (available on GitHub at https://github.com/newchat111/MetaFit-An-Interpretable-Classification-Framework-Under-Small-Sample-Regimes and on PyPI at https://pypi.org/project/metafit/) implementing MetaFit and TreeDiff, supporting their application and further evaluation.

# Results

## MetaFit framework

A key consideration in MetaFit is how task-level knowledge and empirical observations are brought together during decision-tree construction (**Fig. 1a**). In such settings, MetaFit allows the LLM to determine numerical thresholds directly, using the task descriptions and feature variable semantics provided in the metadata. As the amount of validation data increases, empirical evaluation can provide a more informative basis for numerical threshold refinement. MetaFit therefore uses a complementary strategy in which the LLM specifies admissible threshold intervals instead of exact values. Differential evolution[26] is then used to search within these intervals, allowing empirical observations to determine the final thresholds while preserving the tree structure and numerical constraints proposed by the LLM.

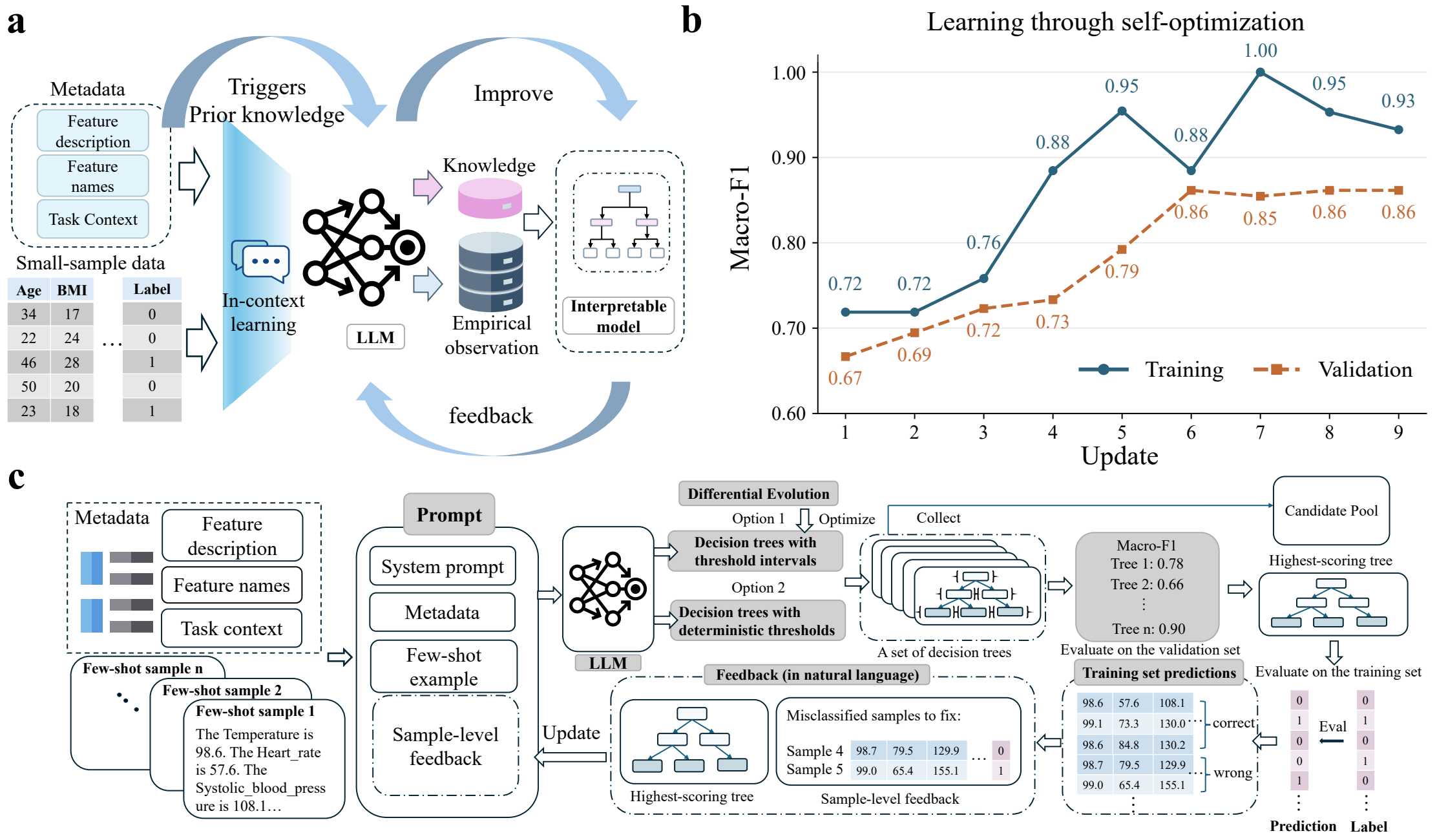

**Fig. 1 | Overview of MetaFit. (a)** Task metadata, including variable descriptions and task context, is combined with limited labelled observations to guide LLM-assisted decision-tree construction. Iterative feedback supports the refinement of candidate trees. (**b)** A demonstration of iterative optimization drawn from a run on the dataset *QSAR Biodegradation*. **(c)** Detailed workflow of MetaFit. The LLM generates candidate decision trees with either numerical splitting thresholds or threshold intervals, which can be optimized using differential evolution. Candidate trees are collected in a pool and evaluated using validation data, while prediction outcomes and decision paths from the training set are returned to the LLM as feedback for subsequent updates. The process does not require updating the LLM parameters.

Beyond numerical threshold selection, MetaFit progressively refines candidate decision trees through iterative generation (**Fig. 1b**) and performance-based feedback[27-29]. The feedback contains the tree structure, sample-level decision paths, and selected prediction outcomes, including misclassified samples, providing information about both predictive performance and the specific paths associated with unsuccessful decisions (**Fig. 1c**). This feedback informs subsequent tree generation, while candidate trees are retained for evaluation and selection.

## LLM knowledge complements limited data

To evaluate whether LLM-guided tree construction improves prediction under limited data, we compared MetaFit with conventional decision-tree algorithms and LLM-assisted approaches across nine classification tasks. MetaFit achieved higher macro-F1 than conventional single-tree learners (CART, C4.5, TAO and DL8.5) across most dataset-budget combinations (**Fig. 2a**). Among these conventional tree learners, C4.5 exceeded MetaFit on *QSAR Biodegradation* with $n = 60$ and on *WDBC* with $n = 80$. Detailed performance scores are presented in **Supplementary Table 2**.

MetaFit is competitive with ensemble methods such as XGBoost (**Fig. 2a**). We compare MetaFit with XGBoost to demonstrate that MetaFit makes accurate predictions comparable to state-of-the-art models and retains its simplicity for interpretation. Among the broader tabular-learning baselines, XGBoost became increasingly competitive as the development-set size increased. At $n = 60$ and $n = 80$, MetaFit achieved the highest mean macro-F1 on eight of nine tasks, whereas MetaFit tied with XGBoost on *Splice*. At $n = 100$, XGBoost surpassed MetaFit on *Heart Statlog* and *QSAR Biodegradation*. These results indicate that MetaFit's advantage is most evident at smaller data budgets, while retaining the direct interpretability of a single decision tree in settings where its predictive performance approaches that of XGBoost.

## MetaFit transfers prior knowledge efficiently

MetaFit also consistently outperformed the two LLM-assisted baselines, FeatLLM and LLEGO, achieving a higher mean macro-F1 in most datasets, as shown in **Fig. 2a**. The main exception was *GOSSIS*, where FeatLLM and LLEGO achieved higher macro-F1 in some evaluated settings. These comparisons indicate that the gains achieved by MetaFit are not shared uniformly by other approaches incorporating LLMs. These results indicate that MetaFit’s gains stem specifically from its metadata-guided design, dual threshold strategy and iterative refinement. Detailed results are presented in **Supplementary Table 2**.

## Weak signals are captured by MetaFit

We further examined performance on tasks for which accurate classification remained difficult across the evaluated methods. For *Diabetes US*, *GOSSIS*, *ILPD* and *SCRIPT-X2B8*, no method achieved a macro-F1 above 0.65. Still, MetaFit is able to surpass all baselines with noticeable improvements on these 4 difficult tasks at $n = 60$ and $n = 80$ (**Fig. 2a**). Performances on these datasets demonstrate that LLMs are able to utilize the features with faint signals to enhance the predictive power of decision trees, demonstrating that the prior knowledge has assisted the LLM to fit a model that generalizes beyond the empirical data. This capability is particularly valuable in biomedical research where predictive signals are often subtle and labeled data are limited. Although prediction remains challenging on these datasets, the explicit rules learned by MetaFit allow the variables and conditions underlying individual classifications to be examined directly.

## Interpretability of MetaFit

The decision trees constructed by MetaFit allow individual predictions to be traced through explicit splitting rules. As illustrated in **Fig. 3a**, worst concave points (V28) and worst nuclear area (V24) are incorporated into the decision tree generated by MetaFit. Beyond the interpretability of the decision tree itself, MetaFit also provides natural-language rationales for the proposed tree structure. Specifically, MetaFit instructs the LLM to explain its feature selection and decision rules based on relevant prior knowledge. As shown in **Fig. 3a**, the LLM provides a biomedical rationale for selecting these two features and describes their potential relationships with breast cancer. By combining transparent decision paths with knowledge-based explanations, MetaFit enables researchers to examine how predictions are made and the biomedical rationale underlying the proposed decision rules. This dual interpretability facilitates the assessment of model plausibility and provides insights for further biomedical investigation.

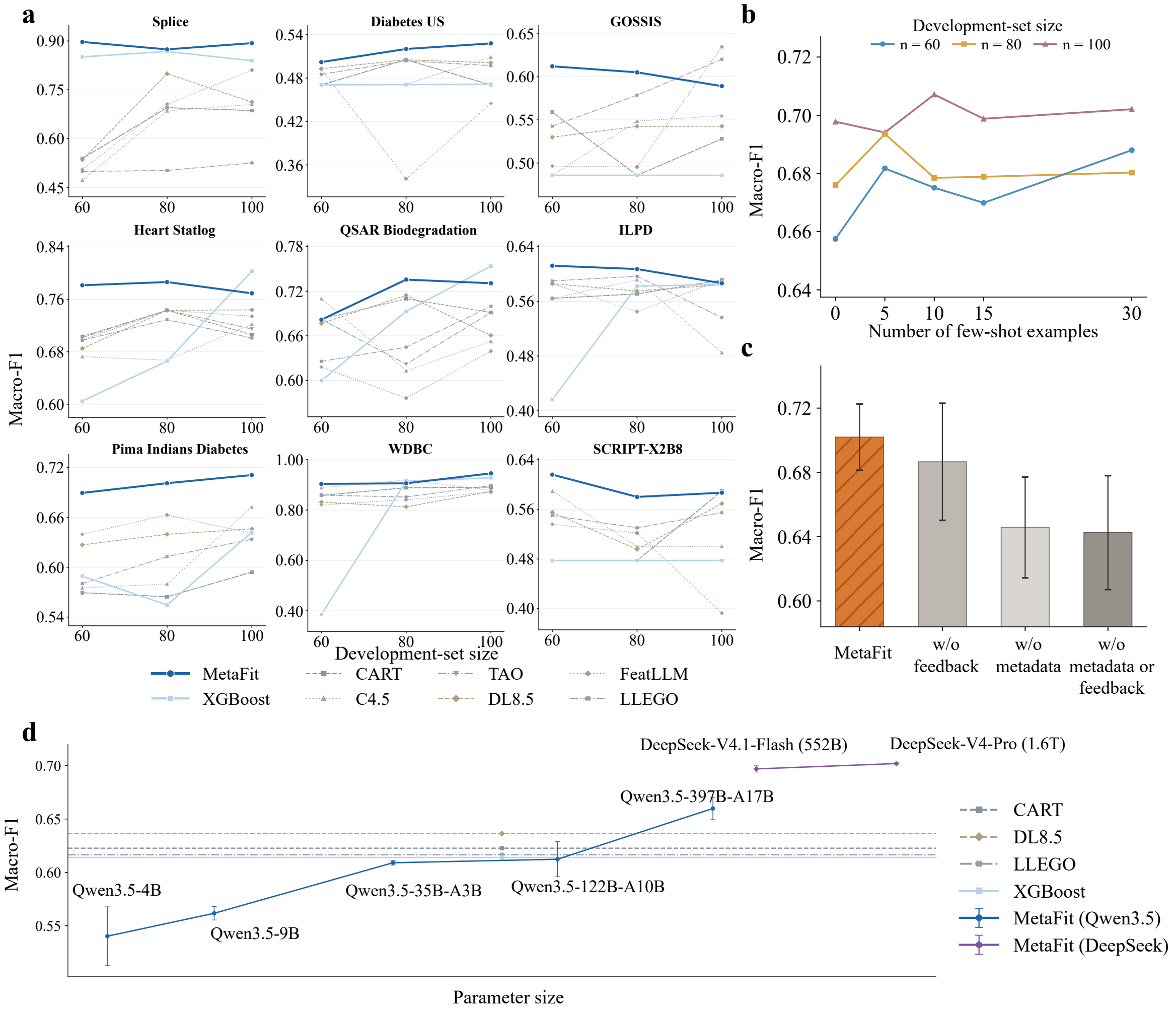

**Fig. 2 | Overall performance, sensitivity analysis and ablation study**. (**a)** Test macro-F1 of MetaFit and the baselines across development-set sizes of 60, 80 and 100 samples. (**b)** MetaFit’s test macro-F1 as the number of shots varies, shown separately for each development-set size. MetaFit used direct threshold generation at $n = 60$ and $n = 80$ and interval-based refinement at $n = 100$. (**c)** Performance of full MetaFit and configurations that omit feedback, metadata, or both. (**d)** Scalability analysis showing consistent performance gains as parameter size grows.

## Sensitivity to the Number of In-Context Examples

We examined the effect of the number of in-context examples provided to the LLM, varying the number of shots from 0 to 30 across three development-set sizes (**Fig. 2b**). Introducing a small number of examples improved predictive performance in some settings, particularly at development-set sizes of 60 and 80. However, further increasing the number of shots did not consistently yield additional improvements, with performance remaining relatively stable across configurations. These results suggest that MetaFit can achieve competitive predictive performance with relatively few in-context examples, potentially reducing the need for extensive tuning of this parameter.

## Ablation Analysis

MetaFit leverages metadata to construct effective decision trees and employs iterative feedback to progressively refine them. To investigate the contributions of these two components to MetaFit's performance, we conducted an ablation study (**Fig. 2c**) by removing each component individually and in combination. The results show that removing iterative feedback caused a modest decline in performance, whereas removing metadata led to a substantial decrease in performance. Furthermore, removing both components resulted in a similarly large performance drop, with performance remaining comparable to that observed when metadata alone was removed. The comparatively small additional decline when feedback was removed alongside metadata is also consistent with feedback being less effective in the absence of task-level semantic information. Detailed performance results for each dataset are presented in **Supplementary Table 4**.

## Robustness to class imbalance

MetaFit also maintained strong performance on datasets with severe class imbalance (**Table 1**), a common challenge in biomedical classification. It achieved the highest mean macro-F1 on *GOSSIS*, *SCRIPT-X2B8* and *Diabetes US* across all three development-set sizes, except for *GOSSIS* at $n = 100$ (**Fig. 2a**). These results indicate that MetaFit's performance advantage was not restricted to relatively balanced classification tasks but also extended to settings where limited labeled data were accompanied by skewed class distributions.

## MetaFit benefits from larger language models

MetaFit scales with the parameter size of the LLM. To study the relationship between the overall performance and the parameter size, we deployed models from the Qwen3.5 family and from the DeepSeek family[47,48]. In **Fig. 2d**, we observe substantial performance gains as the parameter size grows. This observation is significant because it suggests that MetaFit’s generalizability is highly correlated with the model’s capability. As LLMs become more capable in reasoning and knowledge transferring, we envision that MetaFit will be able to turn these abilities into decision trees that are more generalizable and interpretable. During the experiment, we noticed that small models in the Qwen3.5 family with parameter size smaller than 397 billion were unable to follow the prompt instructions correctly, causing runtime error during iterations. We therefore completed the run by varying the temperature or by turning off random sampling. It is also worth noticing that those smaller models were outperformed by the baselines. See **Supplementary Information 5.6** and **Supplementary Figure 4** for the complete results.

## Case Study

The *Pima Indians Diabetes* dataset[40] contains records from 768 women of Pima Indian heritage aged 21 years or older. The task is to classify diabetes status using eight predictors: number of pregnancies, plasma glucose, diastolic blood pressure, skinfold thickness, serum insulin, BMI, diabetes pedigree function and age. To illustrate model behaviour under limited-data conditions, we used a development set of 80 randomly selected samples and examined one representative seeded run.

**Table 1 | Dataset statistics.** Features are counted after preprocessing. Label distributions report the percentage of samples in each class.

| Dataset | Task | Samples | Features | Label distribution |
| --- | --- | ---: | ---: | --- |
| *Pima Indians Diabetes* | Predict diabetes outcome in Pima Indian women from clinical measurements and pregnancy history. | 768 | 8 | 65.1% / 34.9% |
| *Diabetes US* | Predict hospital readmission within 30 days for patients with diabetes from encounter and treatment records. | 101,766 | 305 | 88.8% / 11.2% |
| *GOSSIS* | Predict death during an ICU stay from admission data and first-day physiological and laboratory measurements. | 131,051 | 83 | 94.4% / 5.6% |
| *Heart Statlog* | Identify the presence of heart disease from demographic, clinical, and exercise-related measurements. | 270 | 13 | 55.6% / 44.4% |
| *ILPD* | Distinguish patients with liver disease using demographics and biochemical blood measurements. | 583 | 11 | 71.4% / 28.6% |
| *QSAR Biodegradation* | Predict whether chemicals are readily biodegradable from molecular descriptors. | 1,055 | 41 | 66.3% / 33.7% |
| *Script X2B8* | Predict next-day intubation status in ventilated ICU patients with pneumonia from clinical measurements. | 3,689 | 55 | 8.6% / 91.4% |
| *Splice* | Classify DNA sequences as exon-intron boundaries, intron-exon boundaries, or neither. | 3,190 | 287 | 24.0% / 24.1% / 51.9% |
| *WDBC* | Classify breast masses as benign or malignant from cell-nucleus features measured in fine-needle aspirate images. | 569 | 30 | 62.7% / 37.3% |

At the first update, MetaFit produced a decision tree with training-set and validation-set macro-F1 scores of 0.604 and 0.624, respectively. As the LLM continues to receive feedback from the previous update, we observe a significant increase in the performance on both training set and validation set (**Fig. 4a**), indicating that the LLM is gradually refining the posterior by adjusting its prior knowledge with the empirical observations. In **Fig. 4b** and **Fig. 4c**, we show the structural differences between the two trees from the first update and the fifth update, with the latter outperforming the former on the test set.

TreeDiff provides a more detailed comparison of the prediction errors made by two decision trees, beyond their overall performance scores (**Supplementary Figure 1**). We compared the tree returned by MetaFit at update 5 (**Fig. 4c**) with the tree fitted by CART (**Fig. 4d**) to illustrate how TreeDiff identifies leaf-level differences in predictive performance. In the TreeDiff matrix (**Fig. 4e**), the rows represent MetaFit leaves and the columns represent CART leaves. Negative values indicate lower expected risk that will be incurred by MetaFit on shared patients, whereas positive values indicate fewer errors made by CART.

MetaFit made fewer errors among the 59 patients shared by leaves M8 and C2, misclassifying 15 patients compared with CART’s 44, yielding a regret of −0.042. Similarly, among the 76 patients shared by M8 and C1, MetaFit made 30 errors compared with CART’s 46, yielding a regret of −0.023. Conversely, CART performed better in the region shared by M5 and C2, making one error compared with MetaFit’s five among six patients, yielding a regret of +0.006. Zero regret has two distinct interpretations: M4 and C1 shared 128 patients and each misclassified 29 samples, whereas M2 and C3 shared no patients because their decision paths impose incompatible age conditions.

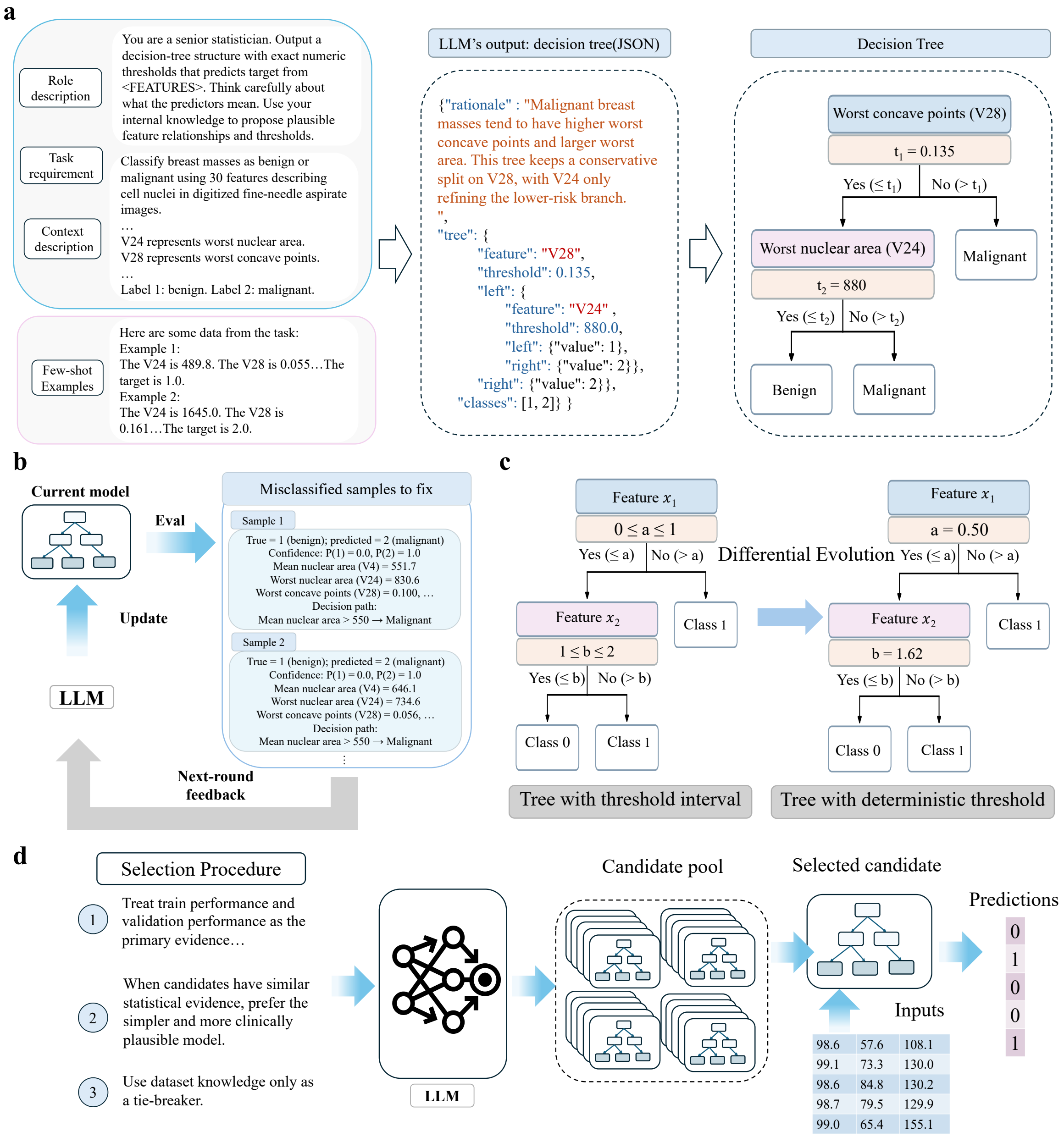

**Fig. 3 | Prompt structure of MetaFit**. (**a)** The base prompt, metadata and few-shot samples. The base prompt specifies the role assigned to the LLM and the prediction task. The illustrated example shows a decision tree returned in JSON format, together with the LLM's rationale. (**b)** An example of feedback provided to the LLM. (**c)** Optimization of decision tree with threshold intervals. (**d)** The LLM considers both semantic information and evaluation results to select the final decision tree from the candidate pool. Predictions are made by the selected candidate.

Together, these comparisons reveal how the two trees perform within specific patient subgroups, allowing researchers to assess whether an overall performance advantage reflects improvements across clinically relevant groups or gains concentrated in a particular region. By linking the expected risk reductions to explicit decision paths, TreeDiff numerically makes these trade-offs visible and supports model selection according to the target population and the clinical consequences of misclassification.

## Metadata is a knowledge trigger

Task metadata shapes not only the predictive performance of MetaFit but also the clinical relevance of its learned decision rules. To examine this effect, we compared two trees constructed by MetaFit on the *Pima Indians Diabetes* dataset, with and without access to task metadata. Principal Component Analysis (PCA) was applied to visualize their predictions (**Fig. 5a, b**). Comparing intersecting decision regions showed that metadata enabled several corrective shifts that improved generalization.

The most significant improvement occurred in region $M1 \cap N4$ with a reduction in empirical risk of 0.0247 (**Fig. 5c, d**). The 27 test-set patients in this region had BMI $\leq 29.5$ $kg/m^2$, two-hour plasma glucose $\leq 122.85$ mg/dL and a diabetes pedigree function value $> 0.740$ (a score summarizing family history and inherited risk of diabetes). The tree without metadata classified all 27 patients as positive, whereas the metadata-informed tree classified all 27 patients as negative, correcting 22 false positives while introducing 5 false negatives. This distinction is consistent with clinical knowledge that distinguishes familial susceptibility from biochemical evidence of diabetes. According to a clinical guideline, the observed two-hour glucose values of 82–119 mg/dL were below the threshold for impaired glucose tolerance (140 mg/dL) in a standard oral glucose tolerance test[49].

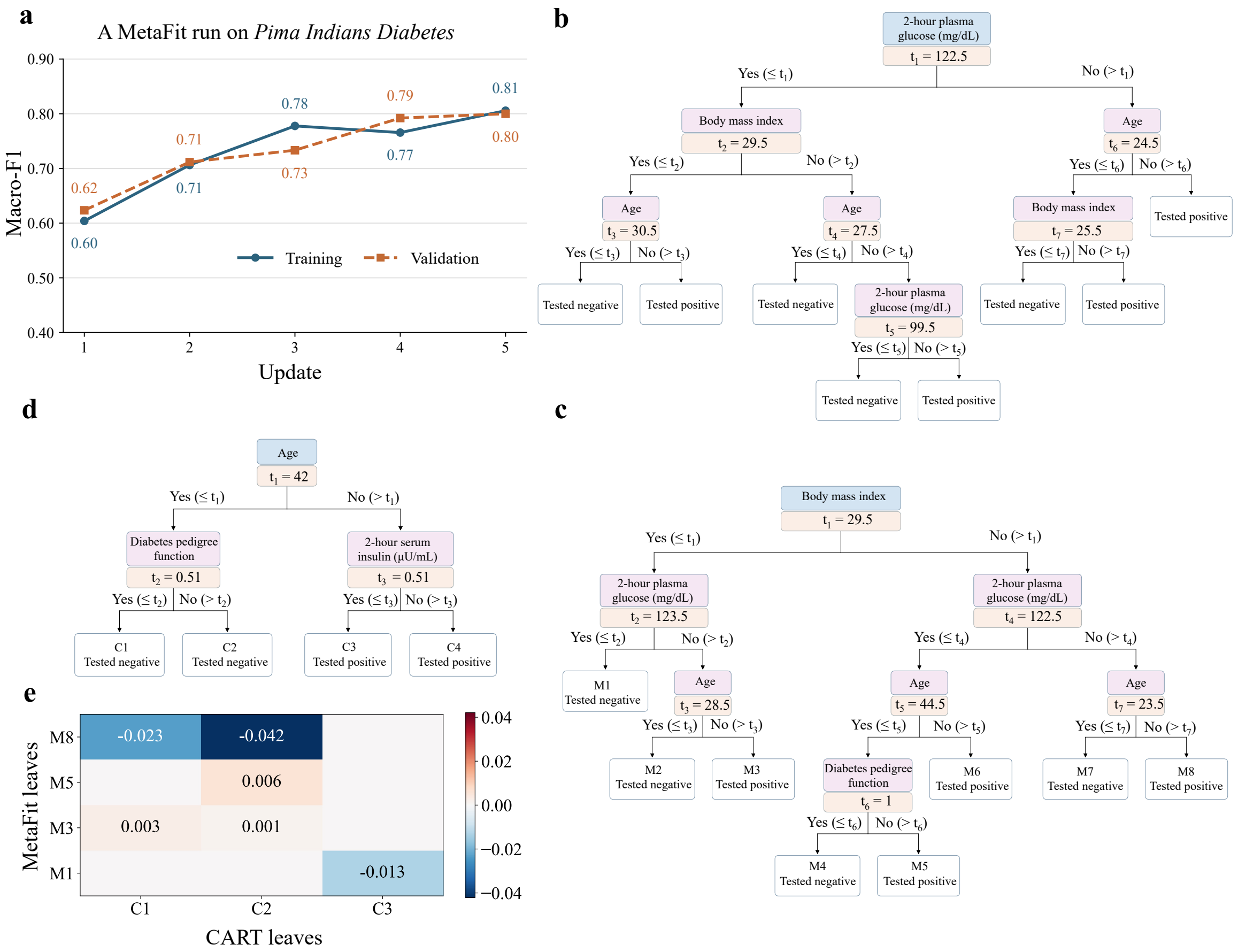

**Fig. 4 | A demonstration of MetaFit and TreeDiff on the dataset *Pima Indians Diabetes*.** (**a)** Training and validation macro-F1 scores across five updates in a representative run. (**b, c, d)** Decision trees fitted by MetaFit at the first update (**b**) and the fifth update (**c**). We also show the tree fitted by CART for comparison (**d**). **(e)** We compare the MetaFit tree at update 5 (**c**) with the CART tree (**d**) using TreeDiff.

Similar changes were observed in regions $M4 \cap N2$, $M4 \cap N4$ and $M7 \cap N6$, where the metadata-informed tree also made fewer classification errors (**Fig. 5d**). Together, these observations suggest that access to metadata can help distinguish indicators of disease susceptibility from biochemical evidence of disease when learning from limited observations.

## Discussion

MetaFit addresses the challenge of learning accurate, interpretable decision rules from limited labelled observations. By incorporating task metadata, it brings the scientific context of the measured variables into decision-tree construction, complementing the patterns observed in the available data. Iterative feedback further allows candidate trees to be revised using sample-level prediction outcomes and decision paths. Beyond its predictive advantages in low-data regimes, MetaFit retains intrinsic interpretability by producing a single decision tree with explicit splitting variables and thresholds that can be examined independently of the LLM.

Our results support the hypothesis that task-level semantic information accessible through LLMs is particularly valuable when labeled data are limited. MetaFit showed its greatest performance advantage at the smaller development-set sizes, while strong data-driven methods became increasingly competitive as more labeled samples were available. This pattern reflects the central difficulty of learning reliable decision rules from limited observations. With only a small number of observations, the data would support multiple competing tree structures, making it difficult to determine reliable splitting variables and decision rules from statistical evidence alone. Information about the task, variables and class semantics provides an additional source of information that can help narrow this search. As the development set grows, the observed data themselves become more informative, and the relative benefit of LLM-based guidance correspondingly decreases. The metadata ablation provides further evidence for the importance of task-specific information. MetaFit does not present the LLM with feature values in isolation; it also provides descriptions of the prediction task, input variables and encoded class labels.

Removing this information reduced predictive performance, indicating that the semantic context associated with the tabular variables contributes to tree construction. This distinction is particularly relevant to biomedical data, where the interpretation of a measurement depends on the biological or clinical quantity it represents.

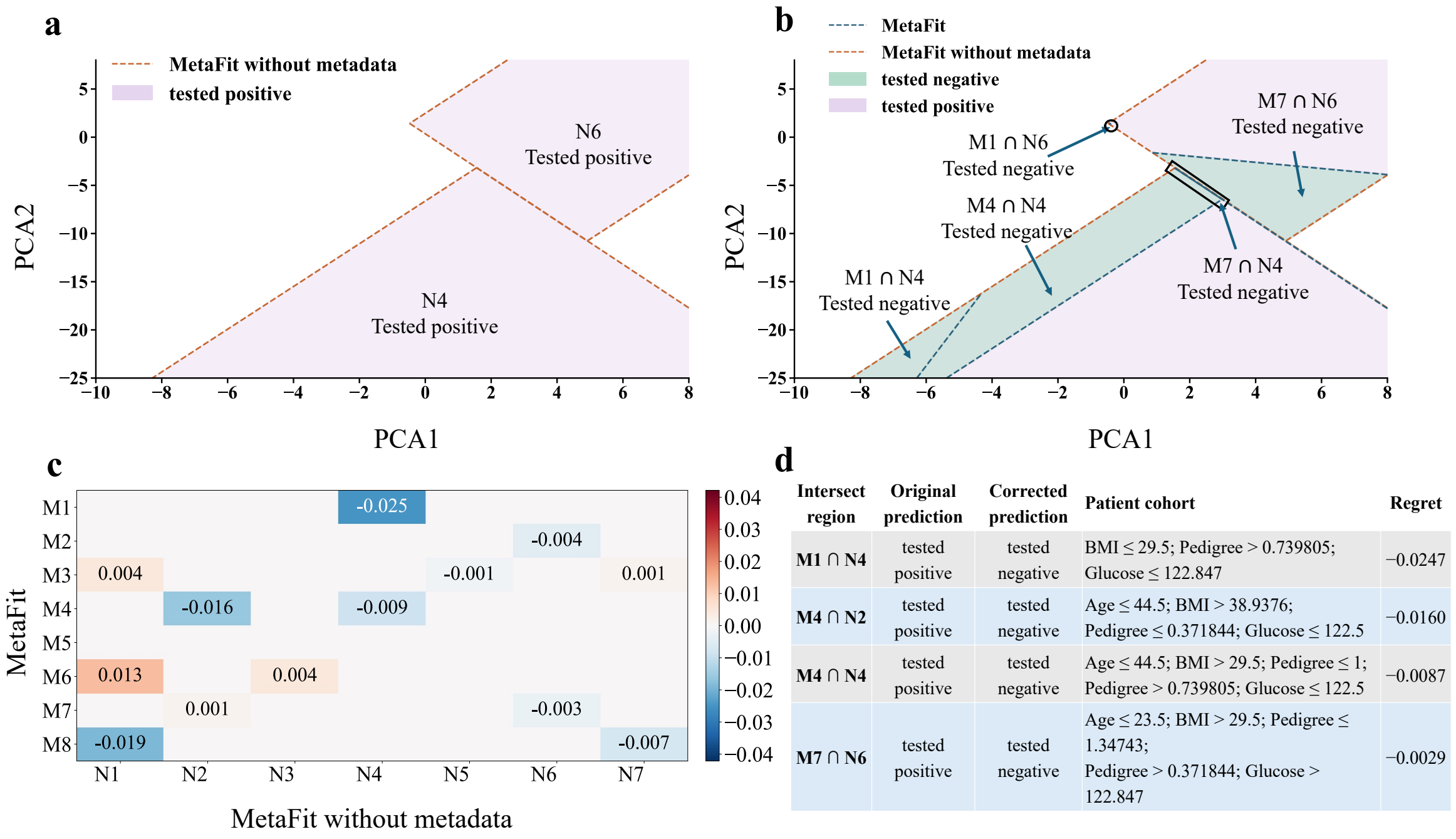

**d**

| Intersect region | Original prediction | Corrected prediction | Patient cohort | Regret |
| --- | --- | --- | --- | --- |
| **M1 ∩ N4** | tested positive | tested negative | BMI ≤ 29.5; Pedigree > 0.739805; Glucose ≤ 122.847 | −0.0247 |
| **M4 ∩ N2** | tested positive | tested negative | Age ≤ 44.5; BMI > 38.9376; Pedigree ≤ 0.371844; Glucose ≤ 122.5 | −0.0160 |
| **M4 ∩ N4** | tested positive | tested negative | Age ≤ 44.5; BMI > 29.5; Pedigree ≤ 1; Pedigree > 0.739805; Glucose ≤ 122.5 | −0.0087 |
| **M7 ∩ N6** | tested positive | tested negative | Age ≤ 23.5; BMI > 29.5; Pedigree ≤ 1.34743; Pedigree > 0.371844; Glucose > 122.847 | −0.0029 |

**Fig. 5** | Decision boundaries on *Pima Indians Diabetes* after PCA transformation for comparing the effect of metadata. (**a)** Positive-class decision boundaries of the MetaFit tree fitted without access to the metadata. (**b)** Comparison with the metadata-informed tree, highlighting regions in which predictions changed from positive to negative. **(c)** A regret matrix to show the predictive difference between the two trees. Leaves like M1,M4, and M7 successfully improved the performance over N4 and N6. (**d)** The selected regions of intersection in **a** and **b** are shown in a table with their corresponding predicted classes, patient cohorts and regret.

By making this context available during tree construction, MetaFit offers a way to incorporate information that is not explicitly represented in conventional numerical tabular learning. While metadata helps the LLM propose plausible candidate structures, these rules must still be tested and revised against observed data through iterative, path-level feedback. Removing iterative feedback led to a modest performance decline on its own, but caused little additional degradation when metadata was also absent—suggesting that iterative refinement depends substantially on the task-specific knowledge elicited by metadata. Together, these findings highlight the complementary roles of semantic guidance and empirical evaluation in MetaFit.

This interaction is also reflected in the final tree, which remains explicit and can therefore be examined after model construction. By decomposing empirical risk differences across jointly defined leaf regions, TreeDiff moves beyond aggregate metrics and links performance gains directly to specific decision paths—clarifying how MetaFit’s learned rules diverge from those of conventional tree algorithms such as CART.

A broader implication of these results is that the value of an LLM does not necessarily depend on using it as the final predictor. In MetaFit, the LLM participates only during model construction; once the final tree has been selected, inference is performed entirely by a deterministic decision tree. The resulting model is therefore compact, directly inspectable and independent of the LLM at deployment time. This separation is important because it provides a way to make use of information acquired during large-scale pretraining without requiring repeated LLM inference or obscuring the rules used to generate predictions. More generally, MetaFit illustrates a setting in which an LLM can assist the construction of a smaller predictive model and outperform conventional algorithms.

Several limitations remain. The current experiments focus on tabular clinical, molecular and related biological prediction tasks, and it remains unclear whether the same advantages will extend to substantially different domains. MetaFit also relies on the quality of the metadata supplied to the LLM. Although the ablation study shows that this information is beneficial, future work should examine the effects of incomplete, ambiguous or inaccurate task and variable descriptions and evaluate alternative ways of representing such information. In addition, the present study uses a fixed LLM and feedback configuration. Comparing different API-based and locally deployed LLMs, alternative feedback strategies and task-adapted models obtained through supervised fine-tuning or reinforcement learning would help establish how these choices affect both tree construction and predictive performance.

# Methods

MetaFit is an LLM-guided framework for constructing task-specific decision trees from limited labeled data. Candidate trees are evaluated against the available observations, and their prediction outcomes and decision paths are used to construct feedback for subsequent rounds of generation. This iterative procedure retains candidate trees across rounds and ultimately produces a standalone deterministic decision tree that requires no LLM access at inference time. The complete prompt template can be found in **Supplementary Information 1.2**. We further introduce TreeDiff to quantify leaf-level differences in empirical risk between fitted decision trees.

## MetaFit Formulation

Let $\mathcal{D}_{\mathrm{tr}} = \{(\mathbf{x}_i, y_i)\}_{i=1}^{n_{\mathrm{tr}}}$ and $\mathcal{D}_{\mathrm{val}} = \{(\mathbf{x}_i, y_i)\}_{i=1}^{n_{\mathrm{val}}}$ denote the training and validation subsets used for model development, where $\mathbf{x}_i \in \mathcal{X}$ is a tabular observation and $y_i \in \mathcal{Y}$ is its class label. We denote by $V$ the task-level metadata supplied to the LLM, including descriptions of the prediction task, input variables, and the semantic meaning of each encoded class label.

A decision tree is represented as $T_{S,\boldsymbol{\theta}}$, where $S$ denotes its discrete specification and $\boldsymbol{\theta}$ denotes its numerical split-threshold vector. Specifically, $S$ specifies the tree topology, the splitting variable at each internal node, and the predicted class assigned to each leaf. The leaf predictions use the encoded class labels, whose semantic meanings are specified in $V$. For a tree with $K$ internal nodes, $\boldsymbol{\theta} = (\theta_1, \ldots, \theta_K)$ contains the corresponding split thresholds. For each internal node $k$, the LLM specifies a single split value if data is extremely limited. Otherwise, the LLM supplies an admissible threshold interval $[l_k, u_k]$. The complete set of threshold intervals is denoted by $\mathcal{I} = \{[l_k, u_k]\}_{k=1}^{K}$. An LLM-generated candidate tree is therefore represented as $C = (S, \mathcal{I})$.

At iteration $t$, MetaFit constructs a few-shot context $\mathcal{B}_t \subset \mathcal{D}_{\mathrm{tr}}$, serializes the labeled tabular examples into natural-language feature–value statements, and combines them with the task metadata $V$. From the second iteration onward, feedback $F_{t-1}$ obtained from the preceding iteration is also incorporated into the prompt. We denote the resulting prompt by $P_t = \mathcal{P}(\mathcal{B}_t, V, F_{t-1})$, where $F_0 = \emptyset$. Given $P_t$, the LLM-based generator $\mathcal{G}$ produces a set of $M$ candidate trees,

$$\mathcal{C}_t = \mathcal{G}(P_t) = \left\{C_t^{(1)}, \ldots, C_t^{(M)}\right\}.$$

If the LLM is instructed to propose threshold intervals, then for each candidate $C_t^{(m)} = \left(S_t^{(m)}, \mathcal{I}_t^{(m)}\right)$, numerical optimization determines a deterministic threshold vector $\boldsymbol{\theta}_t^{(m)*}$ subject to the interval constraints specified in $\mathcal{I}_t^{(m)}$ using the validation set. During this step, the discrete specification $S_t^{(m)}$ remains fixed; only the numerical split thresholds are optimized. If the LLM is prompted to output an exact tree, the LLM directly supplies a deterministic threshold vector $\boldsymbol{\theta}_t^{(m)*}$. The resulting fitted tree is therefore written as $T_{S_t^{(m)},\boldsymbol{\theta}_t^{(m)*}}$. Fitted candidates are evaluated to construct feedback for the next iteration, while candidates generated across iterations are retained in a shared pool for final model selection.

## Threshold optimization

For each candidate with threshold intervals, $C_t^{(m)} = \left(S_t^{(m)}, \mathcal{I}_t^{(m)}\right)$, MetaFit converts the LLM-specified threshold intervals into deterministic split thresholds while keeping the discrete specification $S_t^{(m)}$ fixed. Let the candidate contain $K_t^{(m)}$ internal nodes, with threshold vector $\boldsymbol{\theta}_t^{(m)} = \left(\theta_{t,1}^{(m)}, \ldots, \theta_{t,K_t^{(m)}}^{(m)}\right)$. Each threshold is constrained by its corresponding interval $\left[l_{t,k}^{(m)}, u_{t,k}^{(m)}\right] \in \mathcal{I}_t^{(m)}$. Given the validation set $\mathcal{D}_{\text{val}}$, MetaFit solves

$$\boldsymbol{\theta}_t^{(m)*} = \underset{l_{t,k}^{(m)} \leq \theta_{t,k}^{(m)} \leq u_{t,k}^{(m)},\ k=1,\ldots,K_t^{(m)}}{\arg\max} \mathcal{M}\left(\mathbf{y}_{\text{val}}, T_{S_t^{(m)},\boldsymbol{\theta}_t^{(m)}}(\mathbf{X}_{\text{val}})\right).$$

Here, $\mathcal{M}$ denotes the predefined model-selection metric. Differential Evolution (DE) is used to optimize all split thresholds of a candidate jointly within their respective interval constraints. Because $S_t^{(m)}$ is fixed during this stage, DE modifies neither the tree topology nor the splitting variables or leaf predictions. We show an example of DE optimization in **Fig. 3c**. The DE configuration used in all experiments is provided in the **Supplementary Information 1.2**. We also compared the two threshold generation strategies in **Supplementary Table 3**.

## Iterative feedback

After threshold optimization, MetaFit evaluates all fitted candidates generated at iteration $t$ on the validation set $\mathcal{D}_{\text{val}}$ using the selection metric $\mathcal{M}$, and selects the best-performing candidate of the current iteration for feedback generation. Using a single best-performing candidate provides a consistent reference structure for feedback and avoids mixing potentially conflicting decision paths from multiple trees within the same iteration (**Fig. 1c**). An example is shown in **Fig. 3b**.

The selected tree is subsequently applied to the training set $\mathcal{D}_{\mathrm{tr}}$. For each selected example, MetaFit records the input, ground-truth label, predicted label, and its sample-level decision path. The decision path specifies the sequence of splitting variables and threshold decisions traversed by the example, together with the resulting leaf prediction. The structure of the selected tree is also included in the feedback. Misclassified examples and their corresponding paths highlight decision rules associated with prediction errors, providing the LLM with concrete information for revising subsequent proposals. These components form the structured feedback $F_t$ for iteration $t$. At iteration $t + 1$, $F_t$ is combined with the few-shot context and task-level metadata to construct $P_{t+1}$. The LLM then generates a new set of candidate trees, which undergoes the same threshold generation strategies and feedback procedure. All fitted candidates are added to the candidate pool, and the generation–feedback cycle is repeated for a predefined number of iterations before final candidate selection. We further studied performance sensitivity to the maximum number of feedbacks in **Supplementary Figure 2**.

## Candidate selection

After the predefined number of iterations, all fitted trees generated throughout the iterative search are collected into the candidate pool. We selected the candidate with an LLM using a fixed selection prompt (**Fig. 3d**). We found that selection by the LLM yields more stable models based on structural similarity while keeping high performance compared with selecting the candidate with the highest mean validation score (**Supplementary Figure 3**), further supporting the fact that the prior knowledge is guiding the LLM instead of random guessing.

Because selection based on a single small validation set can favour candidates whose apparent advantage arises from chance fluctuations, MetaFit re-evaluates each candidate using bootstrap resampling of $\mathcal{D}_{\text{val}}$. Let $n_{\text{val}}$ denote the number of validation samples. For each candidate tree $T_j$, we generate $B = 100$ bootstrap replicates, each containing $n_{\text{val}}$ samples drawn independently with replacement from the original validation set. Candidate performance on replicate $b$ is computed as

$$m_j^{(b)} = \mathcal{M}\left(\mathbf{y}_{\text{val}}^{(b)}, T_j\left(\mathbf{X}_{\text{val}}^{(b)}\right)\right), \qquad b = 1, \ldots, B,$$

where $\mathcal{M}$ denotes the model-selection metric. The mean and standard deviation across the 100 bootstrap evaluations are calculated for each candidate to summarize its performance and variability under resampling.

When selecting the final candidate with the LLM, the LLM receives the fitted tree structure, training and validation performance, and task-level metadata describing the dataset and input variables for each candidate. The prompt treats empirical performance as the primary evidence, favouring high bootstrap performance with low variability and considering train–validation agreement when identifying unstable candidates. When candidates show similar statistical evidence, model simplicity and semantic plausibility of the selected features and decision rules are used as secondary criteria. The LLM selects exactly one existing candidate and is not permitted to modify its topology, splitting variables, numerical thresholds, or leaf predictions. The selected deterministic tree constitutes the final MetaFit model and is used for inference.

## TreeDiff

TreeDiff is a leaf-level diagnostic for comparing two fitted decision trees. It provides an additive decomposition of their empirical risk difference over regions jointly defined by the leaves of the two trees, allowing differences in predictive behaviour to be localized to specific decision paths.

We begin from the standard definition of regret. For a predictor $f$, let $R(f)$ denote its expected risk under a loss function $l$, and let $f^*$ denote the Bayes-optimal predictor. The regret of $f$ is defined as

$$\text{Regret}(f) = R(f) - R(f^*).$$

For two predictors $f_A$ and $f_B$, their relative regret is

$$\begin{aligned}
\Delta\,\text{Regret}(f_A, f_B) &= \text{Regret}(f_A) - \text{Regret}(f_B) \\
&= [R(f_A) - R(f^*)] - [R(f_B) - R(f^*)] \\
&= R(f_A) - R(f_B).
\end{aligned}$$

Thus, the Bayes risk cancels in the pairwise comparison, and TreeDiff uses the corresponding empirical risk difference for leaf-level decomposition.

Let $T_A$ and $T_B$ denote two fitted decision trees with leaf sets

$$\mathcal{L}_A = \{l_1^A, \ldots, l_p^A\}, \qquad \mathcal{L}_B = \{l_1^B, \ldots, l_q^B\}.$$

Each leaf defines a region of the input space. We denote the regions associated with $l_i^A$ and $l_j^B$ by $\mathcal{X}_i^A$ and $\mathcal{X}_j^B$, respectively. Their joint leaf region is defined as

$$\mathcal{X}_{ij} = \mathcal{X}_i^A \cap \mathcal{X}_j^B,$$

containing samples that are routed to $l_i^A$ by $T_A$ and to $l_j^B$ by $T_B$.

Given an evaluation dataset $\mathcal{D} = \{(\mathbf{x}_n, y_n)\}_{n=1}^N$, TreeDiff defines the contribution of leaf pair $(i, j)$ to the empirical risk difference as

$$\Delta_{ij} = \frac{1}{N} \sum_{\mathbf{x}_n \in \mathcal{X}_{ij}} [\ell(T_A(\mathbf{x}_n), y_n) - \ell(T_B(\mathbf{x}_n), y_n)],$$

where $\ell$ is the 0–1 loss and $N$ is the total number of samples in $\mathcal{D}$. The normalization uses the size of the full evaluation set rather than the number of samples in the joint region. Each entry therefore measures the contribution of the corresponding leaf pair to the overall empirical risk difference, with regions containing fewer samples contributing proportionally less.

The pairwise contributions are organized into the TreeDiff matrix

$$\mathbf{\Delta} = \left[\Delta_{ij}\right] \in \mathbb{R}^{p \times q},$$

where rows correspond to leaves of $T_A$ and columns to leaves of $T_B$. Because each sample is assigned to exactly one leaf in each tree, the joint leaf regions form a partition of the evaluation data. Consequently,

$$\sum_{i=1}^{p} \sum_{j=1}^{q} \Delta_{ij} = \hat{R}(T_A) - \hat{R}(T_B),$$

where $\hat{R}(T)$ denotes the empirical 0–1 risk of tree $T$. TreeDiff therefore provides an additive leaf-pair decomposition of the overall empirical risk difference between two fitted trees.

Under this definition, $\Delta_{ij} > 0$ indicates that $T_A$ incurs greater empirical loss than $T_B$ in the corresponding joint region, whereas $\Delta_{ij} < 0$ indicates lower empirical loss for $T_A$. When $T_A$ is the MetaFit tree and $T_B$ is the comparison tree, negative entries identify joint leaf regions that contribute to the overall performance improvement of MetaFit.

## Implementation details

We used **DeepSeek-V4-Pro**[47] as our base LLM for all MetaFit experiments, considering its reasoning capability and computational cost. Across all experiments, MetaFit used 15 few-shot examples, a maximum of 10 feedback examples per update and 9 updates in total. Specifically, the LLM generated exact numerical thresholds at development-set sizes of 60 and 80, whereas threshold intervals optimized using differential evolution were employed at a development-set size of 100. The LLM selected the final tree from the candidate pool after all generations. These settings were specified before evaluation and remained fixed across all datasets and data-budget settings. For applications to other tasks, these hyperparameters can be tuned or predefined according to the available data and task requirements. Token usage is available in **Supplementary Table 1**.

## Datasets

We evaluated MetaFit on nine tabular classification datasets spanning clinical, molecular, and related biological prediction tasks (**Table 1**). Seven datasets were obtained from the UCI Machine Learning Repository: *Splice*, *Heart Statlog*, *Indian Liver Patient*, *Pima Indians Diabetes*, *Wisconsin Diagnostic Breast Cancer*, *QSAR Biodegradation*, and *Diabetes US*[30-34,40,41]. These public benchmarks cover heterogeneous feature spaces, including clinical and laboratory measurements, demographic variables, sequence-derived attributes, and molecular descriptors, and therefore provide a diverse test bed for evaluating few-shot tabular learning across different biomedical and biologically related settings.

To extend the evaluation beyond openly available benchmark datasets, we additionally included two controlled-access clinical datasets from PhysioNet, *GOSSIS* and *SCRIPT-X2B8*[35-39]. Both datasets contain semantically defined clinical variables and clinically meaningful prediction tasks, providing a complementary setting in which MetaFit can exploit task-level metadata alongside a limited number of labeled observations. The combination of public benchmarks and controlled-access clinical data allows us to assess MetaFit across datasets that differ substantially in feature semantics, data source, and prediction objective. To comply with PhysioNet’s data usage policy, we used DeepInfra as the API platform to run MetaFit.

## Baselines

We benchmarked MetaFit against three groups of methods covering complementary comparison settings. For decision-tree learning, we included **CART**, **C4.5**, **TAO**, and **DL8.5**[42-45]. **CART** and **C4.5** represent widely used greedy tree-learning algorithms, whereas **TAO** and **DL8.5** provide alternative approaches to optimizing decision-tree structures. For broader tabular prediction, we included **XGBoost**[18], a gradient-boosted tree ensemble. We further compared MetaFit with **FeatLLM**[12] and **LLEGO**[13], two LLM-assisted methods: **FeatLLM** uses LLM-generated rules to construct features for a lightweight predictor, whereas **LLEGO** incorporates LLM-derived semantic information into evolutionary tree learning. This final group enables comparison between different strategies for incorporating LLM information into downstream prediction. Where supported, the same base LLM was used across LLM-assisted methods to reduce variation attributable to the underlying language model.

## Evaluation protocol

For each dataset, we constructed development sets containing 60, 80, or 100 labeled samples to evaluate performance under limited-data regimes. All remaining samples formed the held-out test set, and identical sampled partitions were used across methods within each run. MetaFit and LLEGO used a 3:2 training–validation split within the development set, whereas FeatLLM used the full development set without a separate validation split. For conventional decision-tree methods and XGBoost, hyperparameters were selected by leave-one-out cross-validation (LOOCV) over the development set, and the selected configuration was subsequently fitted on the corresponding training subset. Each experiment was repeated with three random seeds (0, 1 and 2), and results are reported as mean ± s.d. across runs. Macro-F1 was used as the primary evaluation metric, with class-wise F1 scores averaged equally across classes to reduce the influence of class imbalance. Hyperparameter search spaces and method-specific configurations are provided in **Supplementary Information 3.2**.

## Code Availability

The MetaFit source code is available at https://github.com/newchat111/MetaFit-An-Interpretable-Classification-Framework-Under-Small-Sample-Regimes.

## Data Availability

The benchmark datasets are available from the UCI Machine Learning Repository and the OpenML platform: *Splice* (https://archive.ics.uci.edu/dataset/69/molecular-biology-splice-junction-gene-sequences), *Heart Statlog* (https://archive.ics.uci.edu/dataset/145/statlog+heart), *Indian Liver Patient Dataset* (https://archive.ics.uci.edu/dataset/225/ilpd+indian+liver+patient+dataset), *Wisconsin Diagnostic Breast Cancer* (https://archive.ics.uci.edu/dataset/17/breast-cancer-wisconsin-diagnostic), *QSAR Biodegradation* (https://archive.ics.uci.edu/dataset/254/qsar+biodegradation), and *Diabetes 130-US Hospitals* (https://archive.ics.uci.edu/dataset/296/diabetes+130-us+hospitals+for+years+1999-2008). *Pima Indians Diabetes* is available through OpenML (https://www.openml.org/d/37). *GOSSIS-1-eICU*, version 1.0.0 (https://physionet.org/content/gossis-1-eicu/1.0.0/), and *SCRIPT X2B8*, version 1.0.0 (https://physionet.org/content/script-x2b8-dataset/1.0.0/), are available through PhysioNet, subject to their credentialing and data-use requirements.

## Acknowledgements

This work was supported by the Department of Education of Guangdong Province (grant no. 2025ZDZX2065 to Z.L.).

## Author contributions

Z.L. and X.P. conceptualized the study and the MetaFit framework; X.P., X.Z. and Z.L. developed the methodology; K.F. and J.T. contributed to the study design; X.P. implemented the algorithm and developed the open-source Python package; J.L. acquired and preprocessed the datasets; M.Z. provided guidance on data preprocessing; X.P., X.Z. and Z.L. visualized the results and drafted the original manuscript; Z.L. supervised the entire project. All authors reviewed and approved the final manuscript.

## Competing Interests

The authors declare no competing interests.

# Supplementary Information

Title: **Large language models as knowledge-guided optimizers for interpretable small-sample tabular learning**

# Table of Contents

5.6 Scalability

# 1. Supplementary Note: Details of MetaFit

## 1.1 Code Example of MetaFit Library

We developed a Python library that implements MetaFit and TreeDiff. By specifying the configurations and input data in just a few lines of code, researchers can readily execute the MetaFit training pipeline described in the main manuscript.

TreeDiff accepts the decision-tree object from scikit-learn. To compare two trees, TreeDiff accepts two tree objects from either MetaFit or scikit-learn. The returned object is a figure that shows the regret matrix.

```
METADATA = {…} #defines the metadata
Agent = APIAgent(…)#initializes the LLM

logger = TrainerLogger(…) #logs the training history
logger.save_inputs(…)

config = {logger, …} #defines the configuration of MetaFit
trainer = Trainer(config) #initializes the trainer

tree = trainer.fit() #starts the fitting
tree.predict(test_df) #inference
cart = DecisionTreeClassifier(…) #scikit-learn’s decision-tree object
cart.fit(…) #fit a scikit-learn tree

treediff = TreeDiff(tree, cart,…) #initializes TreeDiff
fig = treediff.show_regret_matrix() #stores the regret matrix from TreeDiff
fig.savefig(…) #saves the image to a path
```

## 1.2 Prompt

We develop a dynamic prompt constructor that adapts to different datasets; the client only needs to supply the tabular data, the metadata and the hyperparemeters for MetaFit to run. Below is a complete example of the full instructions that the LLM receives. MetaFit replaces each [placeholder] with its corresponding value when constructing the prompt. MetaFit combines the applicable sections into a tree-generation prompt and sends a separate prompt for final candidate selection

## a System prompt

**Role**

[role_description]

**Shared task instructions**

You are going to output [exact numerical thresholds / threshold intervals] for a DecisionTree that predicts [output_col] from [predictor_columns]. It is a classification problem.

Think very carefully about what the predictors mean. Use your internal knowledge to estimate plausible model parameters or parameter ranges.

[generation_guidance]

When feedback is provided, it contains the previous fitted model, grouped full-training-set error types, a scheduled number of high-confidence misclassified samples to fix, and the remaining feedback budget as high-confidence correct samples to preserve. For DecisionTree feedback, samples may also include the decision path taken through the fitted tree.

Use the previous fitted model as your starting and adjust it conservatively. Prefer local corrections around its fitted thresholds over a completely new model. Change only the problematic subtree or thresholds suggested by the error groups and decision paths.

Treat high-confidence correct samples as do-no-harm constraints. Do not change branches or threshold regions that explain those correct predictions unless the grouped errors strongly justify it.

Use grouped error patterns to make structural corrections instead of overreacting to one row. Preserve useful thresholds; change them only when the error groups, misclassified-sample confidence, and decision paths suggest a specific correction.

Avoid overfitting to one misclassified sample, and do not infer broad changes from low-confidence errors alone.

Your output will be directly parsed by machine learning code, therefore make sure you output it correctly.

The current batch I am going to provide acts as few-shot examples for this update.

The current batch below acts as few-shot labeled examples for this update.

The examples are serialized as natural-language feature-value statements.

Use them to understand the feature meanings and class-label patterns, but do not directly classify rows.

Return only the required JSON model.

You should not construct the tree entirely from the samples I provide to you.

You should follow very strictly to the output format that I am going to provide to you. Do not output anything else other than my given output format. Do not wrap the output in markdown, start with a bracket not '.

IMPORTANT: Output valid JSON only. Use lowercase true/false for boolean values, not Python-style True/False. Use double quotes for all strings and keys.

## b1 Fitting strategy: deterministic thresholds

### proposal_description

decision-tree structures with exact numeric thresholds

### Generation guidance

No numeric optimizer will alter your thresholds. Each exact tree will be evaluated directly on a separate validation split using the selected metric: f1. You do not see those validation rows. Propose exact thresholds that should generalize to that metric rather than trying to reconstruct unseen validation cases.

### Output schema

Here is the output format:

```
{
  "rationale": "<Brief model rationale: explain the feature-target relationships and causality used in the model.
    Use the error samples only to test this rationale; do not rely on them heavily.>",
  "tree": {
    "feature": "<feature_name>",
    "threshold": <threshold_value>,
    "left": {
      "feature": "<feature_name>",
      "threshold": <threshold_value>,
      "left": {
        "value": [<class_1>, <class_2>, ...]
      },
      "right": {
        "value": [<class_1>, <class_2>, ...]
      }
    },
    "right": {
      "value": [<class_1>, <class_2>, ...]
    }
  },
  "classes": [<class_label_1>, <class_label_2>, ...]
}
```

*note:

- Internal (split) nodes MUST have "feature" and "threshold".
- Leaf nodes MUST have "value": [<class_1>, <class_2>, ...] and NO "feature" or "threshold".
- You can nest "left" and "right" as deeply as needed to fit the data.
- For each leaf, set the predicted class to 1 and all others to 0.

## b2 Fitting strategy: threshold intervals

**proposal_description**

decision-tree structures whose thresholds are lower/upper ranges

**Generation guidance**

A numeric optimizer will choose exact thresholds within your ranges using a separate validation split and will target the selected metric: f1. You do not see those validation rows. Propose ranges that should generalize to that metric rather than trying to reconstruct unseen validation cases.

**Output schema**

Here is the output format:

```
{"rationale": "<Brief model rationale: explain the feature-target relationships and causality used in the model. Use the error samples only to test this rationale; do not rely on them heavily.>",
  "tree": {
    "feature": "<feature_name>",
    "threshold": {"lower": <lower_bound>, "upper": <upper_bound>},
    "left": {
      "feature": "<feature_name>",
      "threshold": {"lower": <lower_bound>, "upper": <upper_bound>},
      "left": {
        "value": [<class_1>, <class_2>, ...]},
      "right": {
        "value": [<class_1>, <class_2>, ...]
      }},
    "right": {
      "value": [<class_1>, <class_2>, ...]
    }
  },
  "classes": [<class_label_1>, <class_label_2>, ...]}
```

*note:

- Internal (split) nodes MUST have "feature" and "threshold". The "threshold" must be an object with "lower" and "upper" bounds.
- Leaf nodes MUST have "value": [<class_1>, <class_2>, ...] and NO "feature" or "threshold".
- "classes" field must have names that exactly match the labels. Do not use descriptive name inside "classes" otherwise there would be an error.
- You can nest "left" and "right" as deeply as needed to fit the data.
- For each leaf, set the predicted class to 1 and all others to 0.
- The "lower" and "upper" bounds define the acceptable range for the split threshold. The actual threshold will be aggressively optimized on the validation set. Make sure it will generalize well. If you see a perfect score, adjust the ranges to be narrower or prune the tree to prevent overfitting.

## c User prompt

### Dataset metadata

Here is the context of the task. [context_description]

### Labeled few-shot examples

Here are some data from the task:

Example 1:

The [feature_name_1] is [feature_value_1]. The [feature_name_2] is [feature_value_2]. ... The [output_col] is [class_label].

Example 2:

The [feature_name_1] is [feature_value_1]. The [feature_name_2] is [feature_value_2]. ... The [output_col] is [class_label].

[remaining_serialized_examples]

### Iterative feedback

Here is the feedback from your previous attempt.

Think critically on how you can improve the model based on the feedback, Previous fitted model:

[previous_fitted_tree_json]

Full-training-set feedback. Use errors for local fixes and correct samples as do-no-harm constraints:

Training set prediction feedback (showing [n_error_samples] error samples and 0 high-confidence correct samples; [n_training_errors] misclassified in training set; misclassified samples ranked by predicted-class confidence descending):

Error groups from the full training set:

true=[true_label] predicted=[predicted_label]: [error_count] cases

High-confidence misclassified samples to fix:

sample [sample_index] (wrong): true=[true_label], predicted=[predicted_label] | confidence: P([class_label_1])=[probability_1], P([class_label_2])=[probability_2], ... | [feature_name_1]=[feature_value_1], [feature_name_2]=[feature_value_2], ...

decision_path: [feature_name] <= [threshold] (value=[feature_value]) -> ... -> leaf P([class_label_1])=[probability_1], P([class_label_2])=[probability_2], ...

## e Final candidate selection

Select one final model from all exact fitted candidates below.

Each candidate was evaluated on repeated bootstrap samples from the validation set; its bootstrap mean and standard deviation are reported for the selection metric (f1), and full-training performance is included as additional fit context.

Prefer candidates with high bootstrap mean and stable performance (low standard deviation), while using the dataset context only to resolve meaningful model-structure choices.

Dataset context:
[context_description]
Available feature names:
[feature_names]

Selection procedure:

1. Treat train performance and validation performance as the primary evidence. High validation performance doesn't necessarily mean a good model, it could be overfitted on the validation set when train performance is significantly lower then validation performance. Reject models with big gap between train performance and val performance unless there is no any other choice.
2. Prefer a high bootstrap mean with a low bootstrap standard deviation.
3. Use full-training performance to identify unstable train-validation behavior.
4. When candidates have similar statistical evidence, prefer the simpler and more clinically plausible model.
5. Use dataset knowledge only as a tie-breaker. Do not ignore substantially better validation evidence merely because another model appears more plausible.

A perfect training or validation score may indicate overfitting, but it is not sufficient evidence by itself. Consider model complexity, train-validation agreement, bootstrap variability, and feature plausibility together.

Your only job is to choose exactly one existing candidate. Do not create, refine, merge, or modify a model. The selected candidate's stored fitted model will be returned unchanged. If models have similar train and validation performance, prefer models with training performance higher than the validation performance, and the gap between these performances should be small. Overall, your job is to select a model that generalizes the best.

Here are all exact fitted LLM candidates. Each listed tree is ready for inference and will be returned unchanged; no batch-training performance is shown: [candidate_history].

Output only this JSON object, without markdown or explanation:

```
{"selected_candidate_rank": <integer from 1 through the number of listed candidates>}
```

# Prompt variables

| Prompt section | Variable or placeholder | Description |
| --- | --- | --- |
| System prompt | [role_description] | Role assigned to the LLM. |
| System prompt | [exact numerical thresholds / threshold intervals] | Selects the proposal type for the chosen fitting strategy. |
| System prompt | [output_col] | Name of the target column the decision tree predicts. |
| System prompt | [predictor_columns] | Names of the predictor columns supplied for tree generation. |
| System prompt | [generation_guidance] | Strategy-specific instructions for evaluating exact thresholds directly or optimizing thresholds within the proposed intervals. |
| Dataset metadata | [context_description] | Dataset and task context provided during generation and final candidate selection. |
| Few-shot examples | [feature_name_1], [feature_name_2] | Names of features shown in a serialized example or feedback sample. |
| Few-shot examples | [feature_value_1], [feature_value_2] | Observed values of the corresponding features in that sample. |
| Few-shot examples | [class_label] | Observed target label in a labeled example. |
| Few-shot examples | [remaining_serialized_examples] | Additional labeled examples in the same serialized format. |
| Iterative feedback | [previous_fitted_tree_json] | JSON representation of the previous fitted decision tree. |
| Iterative feedback | [n_error_samples] | Number of misclassified samples shown in the feedback. |
| Iterative feedback | [n_training_errors] | Total number of misclassified samples in the full training set. |
| Iterative feedback | [true_label], [predicted_label] | Observed and model-predicted labels for a sample or error group. |
| Iterative feedback | [error_count] | Number of training cases in a given true-label and predicted-label group. |
| Iterative feedback | [sample_index] | Index identifying the misclassified sample shown in the feedback. |
| Iterative feedback | [class_label_1], [class_label_2] | Class names used to label the reported probabilities. |

| **Prompt section** | **Variable or placeholder** | **Description** |
| --- | --- | --- |
| Iterative feedback | [probability_1], [probability_2] | Model probabilities for the corresponding classes. |
| Iterative feedback | [feature_name], [threshold], [feature_value] | Split feature, fitted threshold, and observed feature value at a step in the sample’s decision path. |
| Output schema | <feature_name> | Name of the predictor used at a split node. |
| Output schema | <threshold_value> | Exact numerical split threshold for the deterministic strategy. |
| Output schema | <lower_bound>, <upper_bound> | Lower and upper bounds of the split interval for the interval strategy. |
| Output schema | <class_1>, <class_2> | Leaf-vector entries in class order. The predicted class has value 1 and all other entries have value 0. |
| Output schema | <class_label_1>, <class_label_2> | Class labels in the order used by the leaf vectors. |
| Candidate wrapper | <candidate 1 JSON object …>, <candidate 2 JSON object …> | Illustrative slots for complete candidate objects that follow the required output schema. |

## 1.3 Experiment Settings

We used 15 few-shot examples at each update and a fixed budget of 10 feedback samples. We ran 9 updates in total. DeepSeek-V4-Pro was applied as the base LLM with a temperature of 1.0 and thinking mode disabled. The maximum token count was set to 200,000.

For each candidate that needs threshold optimization, differential evolution jointly optimized its split thresholds within the LLM-proposed intervals to maximize validation macro-F1. The optimizer used a maximum of 3,000 iterations, a convergence tolerance of $10^{-4}$, a population-size multiplier of 15 and with final polishing enabled.

During final candidate selection, each candidate was evaluated on bootstrapped samples from the validation set. The size of each bootstrapped sample was equal to that of the validation set. This evaluation was repeated 100 times to obtain the mean and standard deviation of performance, which were then sent to the LLM for reference.

### 1.4 Ablation Settings

We examined the contributions of task metadata, sample-level feedback and Differential Evolution (DE) to MetaFit through component ablations. The evaluation covered all nine datasets with development-set sizes range from 60 to 100. For DE, we also included $n=140$ for our evaluation to demonstrate its effectiveness against deterministic threshold generation when the data size is large.

a. *w/o Metadata*

The task description was removed, and meaningful predictor names were renamed to C1,C2, and so on. The LLM was additionally instructed not to infer the dataset identity or rely on external dataset-specific or biomedical knowledge.

b. *w/o Sample-level Feedback*

We studied how sample-level feedback contributed to overall performance. We set the number of misclassified samples to 0 while keeping the iterative updates and all other components.

c. *w/o Metadata or Feedback*

The task description and meaningful predictor names were removed together with sample-level prediction feedback. This combined ablation examined performance when neither explicit predictor semantics nor sample-level prediction errors were available to guide subsequent proposals.

## 2. Supplementary Note: Theoretical Setup of TreeDiff

Regret quantifies the expected loss that could be avoided by making optimal decisions. It therefore distinguishes the predictor’s excess loss from the irreducible risk inherent in the data distribution. A reduction in regret indicates that a decision tree has moved closer to optimal predictive performance.

For a researcher comparing two decision trees, a relative regret matrix quantifies the predictive consequences of their different decision rules. Structural differences, such as changes in split features or thresholds, may leave predictive performance unchanged or improve performances in some regions and worsen it in others. Decomposing the regret difference over joint leaf regions identifies where these differences affect prediction loss and how much each region contributes to the overall performance difference. This connects differences in decision paths to measurable predictive outcomes and reveals regional effects that may cancel in an aggregate comparison.

## 2.1 Formal Definition of Regret

Let $(X, Y) \sim P$ denote a feature–label pair drawn from the target distribution, and let $l: \mathcal{A} \times \mathcal{Y} \rightarrow \mathbb{R}_{\geq 0}$ be a loss function, where $\mathcal{A}$ is the prediction or decision space. For a predictor $f: \mathcal{X} \rightarrow \mathcal{A}$, its population risk is $R(f) = \mathbb{E}_{(X,Y) \sim P}[\ell(f(X), Y)]$. A Bayes-optimal predictor $f^*$ minimizes this risk over all measurable predictors: $f^* \in * argmin_f \, R(f)$. The regret of a predictor $f$ is its excess risk relative to the Bayes-optimal predictor:

$$\text{Regret}(f) = R(f) - R(f^*).$$

For two predictors $f_A$ and $f_B$, their relative regret is

$$\begin{aligned} \Delta\, \text{Regret}(f_A, f_B) &= \text{Regret}(f_A) - \text{Regret}(f_B) \\ &= [R(f_A) - R(f^*)] - [R(f_B) - R(f^*)] \\ &= R(f_A) - R(f_B). \end{aligned}$$

## 2.2 An Illustration of TreeDiff

**Supplementary Figure 1** illustrates how TreeDiff constructs a relative regret matrix from two decision trees.

**a**

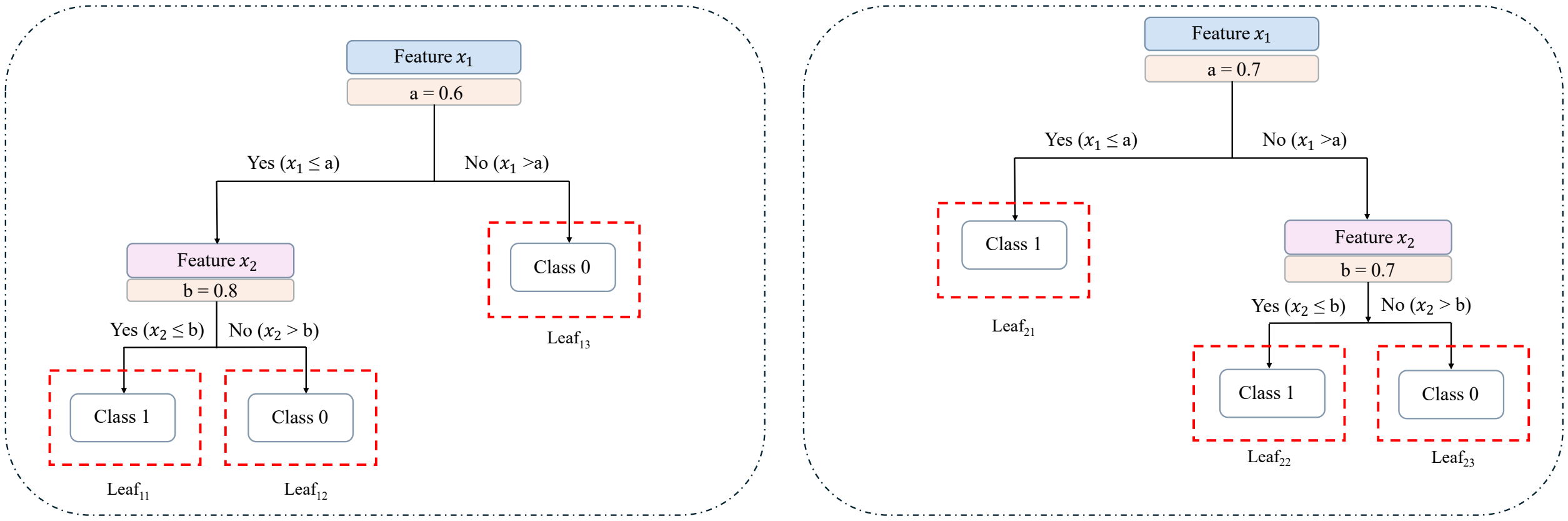

**b**

| | $Leaf_{21}$ | $Leaf_{22}$ | $Leaf_{23}$ |
|---|---|---|---|
| $Leaf_{11}$ | $\Delta\ Regret_{11}$ | $\Delta\ Regret_{21}$ | $\Delta\ Regret_{31}$ |
| $Leaf_{12}$ | $\Delta\ Regret_{12}$ | $\Delta\ Regret_{22}$ | $\Delta\ Regret_{32}$ |
| $Leaf_{13}$ | $\Delta\ Regret_{13}$ | $\Delta\ Regret_{23}$ | $\Delta\ Regret_{33}$ |

Supplementary Figure 1: **Construction of a regret matrix over two distinct decision trees.** **a.** An example of two decision trees and their leaves. **b.** Pairwise calculation for the leaves; The final matrix is a 3×3 table in which each entry is the estimated relative regret between two leaves.

# 3. Supplementary Note: Baselines

## 3.1 Experiment Setup

We evaluated CART, C4.5, TAO, DL8.5, XGBoost, FeatLLM and LLEGO. Development-set sizes of 60, 80 and 100 samples were divided into training and validation subsets at a ratio of 3:2, corresponding to 36/24, 48/32 and 60/40 samples, respectively. The remaining samples constituted the test set. Test data were excluded from model fitting and hyperparameter selection. Macro-F1 was the selection criterion for conventional tree-induction baselines. All methods received the same splits and the held-out test set.

For LLM-based methods, a decision tree was used as the downstream model for FeatLLM after feature engineering; LLEGO used balanced accuracy for evolutionary selection instead of macro-F1, consistent with the original paper.

## 3.2 Training Strategies

### 3.2.1 Tree-induction Baselines

- CART

  Hyperparameters were selected by grid search using leave-one-out cross-validation (LOOCV) over the data outside of the test set. The search included maximum depths of {1, 2, 3, 4, 5}, minimum leaf sizes of {1, 2, 3, 5, 8, 10} and minimum split sizes of {2, 3, 4, 5, 6, 10}. Configurations were ranked by mean fold-wise macro-F1. The selected configuration was subsequently fitted on the training subset and evaluated on the held-out test set.

- C4.5 :

  Hyperparameters were selected using the same LOOCV strategy as CART. The hyperparameter set included pruning confidence factors of {0.1, 0.25, 0.5} and minimum leaf sizes of {1, 2, 3, 5, 8, 10}.

- TAO:

TAO was initialized using the maximum depth and minimum leaf and split sizes selected for CART on each dataset, followed by 20 alternating-optimization iterations. No independent hyperparameter search was performed for TAO. The final model was fitted on the training subset only and evaluated on the test set.

- DL8.5:

  Numerical predictors were converted into binary threshold indicators using distinct values observed in the training subset. The resulting thresholds were also applied to validation and test samples. Maximum depths of {1, 2, 3, 4, 5} and minimum supports of {1, 3, 5, 10} were evaluated. Each configuration was fitted on the training subset, and the candidate with the highest validation macro-F1 was retained for test evaluation. The validation set was used to find the optimal hyperparameters instead of LOOCV to control the runtime of repeated combinatorial optimization.

- XGBoost:

  Hyperparameters were selected using a randomized search over 24 configurations, each evaluated by leave-one-out cross-validation (LOOCV) on the combined training and validation subsets. The configuration with the highest mean cross-validation macro-F1 was selected. The search space included numbers of boosting rounds of {50, 100, 200}, maximum tree depths of {1, 2, 3, 4}, learning rates of {0.03, 0.05, 0.1}, minimum child weights of {1, 3, 5}, row and per-tree feature subsampling ratios of {0.8, 1.0}, L2 regularization coefficients of {1, 10}, L1 regularization coefficients of {0, 0.1}, and minimum split-loss reductions of {0, 0.1}.

### 3.2.2 LLM-assisted Methods

- FeatLLM:

  FeatLLM generated class-specific rules from up to 15 few-shot examples sampled from the combined training and validation subsets. Sampling used approximately balanced class quotas, subject to class availability. Five rule-generation queries were performed at a temperature of 0.5, followed by conversion of the rules into executable feature-extraction functions at a temperature of 0. We used the hyperparameter settings from the original paper. Since FeatLLM is a feature-engineering method, we selected a decision tree fitted by CART as the downstream model for final comparison using the same cross-validation strategy applied previously.

- LLEGO:

  LLEGO guided mutation and crossover within an evolutionary search over decision trees. The initial population contained 25 CART trees, each fitted on a bootstrap sample comprising 25% of the training subset. Maximum tree depth was fixed at four. The search was configured for up to 25 generations, with 25 mutation offspring and 25 crossover offspring per generation, four parent trees per operation, a fitness-guidance parameter $\alpha=0.1$ and a diversity-guidance parameter $\tau=10$. LLM generation used a temperature of 0.7. The training subset was used to initialize the trees and guide evolutionary population selection through training balanced accuracy. The validation subset was used to retain promising candidates and select the final tree according to validation balanced accuracy.

# 4. Supplementary Note: Data

## 4.1 Task

*Splice*

This three-class task identifies splice junctions from 60-nucleotide DNA sequences. Each sequence is classified as an exon–intron boundary (splice donor), an intron–exon boundary (splice acceptor), or neither. The predictors encode nucleotide identities at positions surrounding the candidate junction.

*Heart Statlog*

This binary classification task distinguishes the presence from the absence of heart disease using 13 demographic and clinical predictors. These include age, sex, chest-pain type, blood pressure, cholesterol, electrocardiographic findings and exercise-related measurements.

*Indian Liver Patient Dataset (ILPD)*

This binary task distinguishes patients with liver disease from those without liver disease using demographics and biochemical measurements, including bilirubin, liver enzymes, total protein, albumin and the albumin-to-globulin ratio.

*Diabetes (PID)*

This binary task predicts diabetes status among women of Pima Indian heritage aged at least 21 years using eight clinical predictors, including glucose, blood pressure, insulin, body mass index, pregnancy history, age and a diabetes pedigree function.

*Wisconsin Diagnostic Breast Cancer (WDBC)*

This binary diagnostic task classifies breast masses as benign or malignant using quantitative characteristics of cell nuclei extracted from digitized fine-needle aspirate images. The 30 predictors summarize ten nuclear characteristics, including size, texture and shape.

*QSAR Biodegradation.*

This binary task predicts whether a chemical is readily biodegradable from 41 molecular descriptors representing structural, topological and physicochemical properties. The target distinguishes ready from not-ready biodegradability rather than estimating a continuous degradation rate.

*Diabetes US.*

This dataset contains hospital encounters involving patients with diabetes at 130 US hospitals and integrated delivery networks between 1999 and 2008. The task was to predict early hospital readmission, using demographics, diagnoses, healthcare utilization, laboratory-test information and medication records. The binary target was defined as readmission within 30 days (1), versus later readmission or no recorded readmission (0).

*GOSSIS.*

The GOSSIS-1-eICU dataset contains intensive-care records used to develop severity-of-illness and mortality-prediction models. In our experiments, the task was binary prediction of death during the ICU stay, using patient characteristics, admission information, and physiological and laboratory measurements from the first 24 hours.

*SCRIPT-X2B8.*

This dataset was developed to predict successful next-day extubation among mechanically ventilated ICU patients with known or suspected pneumonia. Each observation represents a patient-day, with clinical measurements aggregated from midnight to 8 a.m., including vital signs, ventilator settings, laboratory results and organ-support treatments. In our experiments, the binary target distinguishes patients who remained intubated the following day (1) from those classified as extubated or early-extubated (0).

### 4.2 Token usage

Estimated token usage was calculated for one complete MetaFit run on each dataset at a development-set size of 100, including input prompts, generated candidate trees and final LLM-based candidate selection. Tokens were counted using a local DeepSeek tokenizer. We considered equally weighted scenarios containing 0 to 10 feedback samples. The reported mean and standard deviation describe variation across these scenarios. See **Supplementary Table 1**.

**Supplementary Table 1: Estimated full-run token usage at development-set size of 100.** Token usage is highly proportional to the number of features of the dataset. Number of shots are fixed at 15.

| Dataset | Features | MetaFit (mean ± scenario SD) |
| --- | ---: | ---: |
| *Splice* | 287 | 416,683 ± 53,386 |
| *Heart Statlog* | 13 | 64,681 ± 4,575 |
| *ILPD* | 11 | 60,803 ± 4,038 |
| *Pima Indians Diabetes* | 8 | 57,712 ± 3,742 |
| *WDBC* | 30 | 85,858 ± 6,944 |
| *QSAR Biodegradation* | 41 | 101,655 ± 8,528 |
| *Diabetes US* | 305 | 711,591 ± 89,341 |
| *GOSSIS* | 83 | 230,384 ± 24,601 |
| *SCRIPT-X2B8* | 55 | 147,439 ± 14,708 |
| Average | — | 208,534 ± 23,318 |

## 5. Supplementary Note: Result Analysis

## 5.1 Overall Performance

**Supplementary Table 2** compares test macro-F1 across nine datasets at development-set sizes of $n = 60$, 80 and 100, with training/validation splits of 36/24, 48/32 and 60/40. MetaFit uses exact LLM-proposed thresholds at $n = 60$ and 80, and threshold intervals optimized by differential evolution (DE) at $n = 100$. Here, $n$ denotes the total development-set size.

## 5.2 Effect of Differential Evolution

**Supplementary Table 3** compares two fitting strategies: threshold interval generation and deterministic threshold generation. DE is less competitive at the two smaller development-set sizes: its reported overall macro-F1 is 0.69 versus 0.70 without DE at both $n = 60$ and $n = 80$. Its average ranks are also worse, at 1.56 versus 1.44 and 1.67 versus 1.33, respectively. These results support interval-based optimization with more development data: a larger validation set provide more reliable evidence for threshold selection.

## 5.3 Ablation Results

**Supplementary Table 4** evaluates the contributions of task metadata and sample-level feedback. The complete MetaFit configuration has the highest reported overall macro-F1 (0.70) and the best average rank (1.83). Removing feedback reduces overall macro-F1 to 0.69 and worsens average rank to 1.97. Removing metadata produces a larger decline, to 0.65 and rank 3.10, while removing both components yields 0.64 and rank 3.04. At this aggregate level, metadata makes the larger contribution to predictive performance.

The complete model outperforms the configuration without metadata on all nine dataset means. The largest difference is on *Splice*, where performance falls from 0.89 to 0.63 (−0.26); removing both metadata and feedback lowers it further to 0.62. Other reductions after removing metadata range from 0.01 on *WDBC* to 0.06 on *Pima Indians Diabetes*, with decreases of 0.05 on *SCRIPT-X2B8* and 0.04 on *Heart Statlog*. The metadata effect is therefore consistent across the evaluated datasets.

**Supplementary Table 2**: Test macro-F1 across all evaluated methods with development-set sizes of n = 60, 80 and 100. Values are means ± sample standard deviations across available model seeds. Average rank averages seed ranks within each dataset, then across datasets. Training/validation sizes are 36/24, 48/32 and 60/40, respectively. Differential Evolution was applied to MetaFit at n = 100.

| **Dataset (n = 60)** | **MetaFit (Ours)** | **XGBoost** | **CART** | **C4.5** | **TAO** | **DL8.5** | **FeatLLM** | **LLEGO** |
|---|---|---|---|---|---|---|---|---|
| *Pima Indians Diabetes* | **0.69 ± 0.03** | 0.59 ± 0.04 | 0.57 ± 0.00 | 0.58 ± 0.00 | 0.57 ± 0.00 | 0.63 ± 0.00 | 0.64 ± 0.00 | 0.58 ± 0.11 |
| *Diabetes US* | **0.50 ± 0.01** | 0.47 ± 0.00 | 0.47 ± 0.00 | 0.47 ± 0.00 | 0.47 ± 0.00 | 0.49 ± 0.00 | 0.49 ± 0.00 | 0.49 ± 0.03 |
| *GOSSIS* | **0.61 ± 0.07** | 0.49 ± 0.00 | 0.56 ± 0.00 | 0.49 ± 0.00 | 0.56 ± 0.00 | 0.53 ± 0.00 | 0.50 ± 0.00 | 0.54 ± 0.05 |
| *Heart Statlog* | **0.78 ± 0.01** | 0.60 ± 0.22 | 0.70 ± 0.06 | 0.67 ± 0.00 | 0.70 ± 0.06 | 0.69 ± 0.00 | 0.70 ± 0.10 | 0.70 ± 0.08 |
| *ILPD* | **0.61 ± 0.01** | 0.42 ± 0.00 | 0.56 ± 0.00 | 0.56 ± 0.00 | 0.56 ± 0.00 | 0.59 ± 0.00 | 0.59 ± 0.01 | 0.59 ± 0.04 |
| *QSAR Biodegradation* | 0.68 ± 0.01 | 0.60 ± 0.02 | 0.68 ± 0.03 | **0.71 ± 0.00** | 0.68 ± 0.03 | 0.68 ± 0.00 | 0.62 ± 0.02 | 0.63 ± 0.05 |
| *SCRIPT-X2B8* | **0.62 ± 0.00** | 0.48 ± 0.00 | 0.48 ± 0.00 | 0.59 ± 0.00 | 0.48 ± 0.00 | 0.56 ± 0.00 | 0.54 ± 0.01 | 0.55 ± 0.05 |
| *Splice* | **0.90 ± 0.02** | 0.85 ± 0.04 | 0.54 ± 0.12 | 0.47 ± 0.00 | 0.54 ± 0.12 | 0.53 ± 0.00 | 0.51 ± 0.09 | 0.50 ± 0.03 |
| *WDBC* | **0.90 ± 0.02** | 0.39 ± 0.00 | 0.86 ± 0.04 | 0.89 ± 0.00 | 0.86 ± 0.04 | 0.83 ± 0.00 | 0.82 ± 0.11 | 0.86 ± 0.02 |
| Overall performance | **0.70 ± 0.02** | 0.54 ± 0.04 | 0.60 ± 0.03 | 0.60 ± 0.00 | 0.60 ± 0.03 | 0.61 ± 0.00 | 0.60 ± 0.04 | 0.60 ± 0.05 |
| Average rank | **1.52** | 6.30 | 5.07 | 4.85 | 5.11 | 4.00 | 4.30 | 4.72 |
| **Dataset (n = 80)** | **MetaFit (Ours)** | **XGBoost** | **CART** | **C4.5** | **TAO** | **DL8.5** | **FeatLLM** | **LLEGO** |
| *Pima Indians Diabetes* | **0.70 ± 0.00** | 0.55 ± 0.14 | 0.56 ± 0.00 | 0.58 ± 0.01 | 0.56 ± 0.00 | 0.64 ± 0.00 | 0.66 ± 0.00 | 0.61 ± 0.08 |
| *Diabetes US* | **0.52 ± 0.02** | 0.47 ± 0.00 | 0.51 ± 0.00 | 0.47 ± 0.00 | 0.51 ± 0.00 | 0.51 ± 0.00 | 0.34 ± 0.03 | 0.50 ± 0.01 |
| *GOSSIS* | **0.61 ± 0.02** | 0.49 ± 0.00 | 0.49 ± 0.00 | 0.55 ± 0.05 | 0.49 ± 0.00 | 0.54 ± 0.00 | 0.50 ± 0.01 | 0.58 ± 0.05 |
| *Heart Statlog* | **0.79 ± 0.01** | 0.67 ± 0.09 | 0.74 ± 0.00 | 0.67 ± 0.09 | 0.74 ± 0.00 | 0.74 ± 0.00 | 0.74 ± 0.00 | 0.73 ± 0.02 |
| *ILPD* | **0.61 ± 0.01** | 0.58 ± 0.01 | 0.57 ± 0.01 | 0.59 ± 0.02 | 0.57 ± 0.01 | 0.58 ± 0.00 | 0.54 ± 0.02 | 0.60 ± 0.00 |
| *QSAR Biodegradation* | **0.74 ± 0.02** | 0.69 ± 0.11 | 0.71 ± 0.00 | 0.61 ± 0.02 | 0.62 ± 0.00 | 0.71 ± 0.00 | 0.58 ± 0.05 | 0.64 ± 0.03 |
| *SCRIPT-X2B8* | **0.58 ± 0.04** | 0.48 ± 0.00 | 0.48 ± 0.00 | 0.50 ± 0.00 | 0.48 ± 0.00 | 0.50 ± 0.00 | 0.52 ± 0.04 | 0.53 ± 0.03 |
| *Splice* | **0.87 ± 0.03** | **0.87 ± 0.02** | 0.70 ± 0.00 | 0.69 ± 0.00 | 0.70 ± 0.00 | 0.80 ± 0.00 | 0.71 ± 0.02 | 0.50 ± 0.05 |
| *WDBC* | 0.91 ± 0.00 | **0.92 ± 0.01** | 0.89 ± 0.00 | **0.92 ± 0.00** | 0.89 ± 0.00 | 0.81 ± 0.00 | 0.84 ± 0.03 | 0.85 ± 0.04 |
| Overall performance | **0.70 ± 0.02** | 0.63 ± 0.04 | 0.63 ± 0.00 | 0.62 ± 0.02 | 0.62 ± 0.00 | 0.65 ± 0.00 | 0.60 ± 0.02 | 0.62 ± 0.03 |
| Average rank | **1.59** | 4.61 | 5.15 | 4.72 | 5.44 | 4.13 | 5.54 | 4.37 |
| **Dataset (n = 100)** | **MetaFit* (Ours)** | **XGBoost** | **CART** | **C4.5** | **TAO** | **DL8.5** | **FeatLLM** | **LLEGO** |
| *Pima Indians Diabetes* | **0.71 ± 0.01** | 0.64 ± 0.05 | 0.59 ± 0.00 | 0.67 ± 0.00 | 0.59 ± 0.00 | 0.65 ± 0.00 | 0.64 ± 0.02 | 0.63 ± 0.07 |
| *Diabetes US* | **0.53 ± 0.02** | 0.47 ± 0.00 | 0.47 ± 0.00 | 0.51 ± 0.00 | 0.47 ± 0.00 | 0.50 ± 0.00 | 0.44 ± 0.02 | 0.50 ± 0.00 |
| *GOSSIS* | 0.59 ± 0.05 | 0.49 ± 0.00 | 0.53 ± 0.00 | 0.55 ± 0.00 | 0.53 ± 0.00 | 0.54 ± 0.00 | **0.63 ± 0.05** | 0.62 ± 0.04 |
| *Heart Statlog* | 0.77 ± 0.03 | **0.80 ± 0.03** | 0.71 ± 0.02 | 0.72 ± 0.00 | 0.71 ± 0.01 | 0.74 ± 0.00 | 0.73 ± 0.00 | 0.70 ± 0.07 |
| *ILPD* | **0.59 ± 0.02** | 0.58 ± 0.02 | **0.59 ± 0.00** | 0.48 ± 0.00 | **0.59 ± 0.00** | 0.58 ± 0.00 | **0.59 ± 0.00** | 0.54 ± 0.02 |
| *QSAR Biodegradation* | 0.73 ± 0.03 | **0.75 ± 0.03** | 0.69 ± 0.04 | 0.65 ± 0.00 | 0.69 ± 0.04 | 0.66 ± 0.00 | 0.64 ± 0.00 | 0.70 ± 0.05 |
| *SCRIPT-X2B8* | **0.59 ± 0.02** | 0.48 ± 0.00 | **0.59 ± 0.00** | 0.50 ± 0.00 | **0.59 ± 0.00** | 0.57 ± 0.00 | 0.39 ± 0.00 | 0.55 ± 0.00 |
| *Splice* | **0.89 ± 0.02** | 0.84 ± 0.02 | 0.69 ± 0.14 | 0.71 ± 0.00 | 0.69 ± 0.14 | 0.71 ± 0.00 | 0.81 ± 0.00 | 0.53 ± 0.00 |
| *WDBC* | **0.95 ± 0.01** | 0.93 ± 0.01 | 0.89 ± 0.02 | 0.88 ± 0.00 | 0.89 ± 0.02 | 0.87 ± 0.00 | 0.87 ± 0.01 | 0.90 ± 0.01 |
| Overall performance | **0.70 ± 0.02** | 0.67 ± 0.02 | 0.64 ± 0.02 | 0.63 ± 0.00 | 0.64 ± 0.02 | 0.65 ± 0.00 | 0.64 ± 0.01 | 0.63 ± 0.03 |
| Average rank | **1.85** | 3.87 | 5.13 | 5.17 | 5.11 | 4.67 | 5.17 | 4.89 |

* The LLM proposes trees with threshold intervals and optimized with DE.

The contribution of feedback is more heterogeneous. The complete model has higher means on five datasets, ties on *ILPD* and *SCRIPT-X2B8*, and performs worse on *GOSSIS* and *QSAR Biodegradation*. The largest gain associated with feedback is on *Heart Statlog* (0.78 versus 0.69), followed by *Splice* (0.89 versus 0.85). On *Heart Statlog*, removing feedback also increases the reported averaged seed SD from 0.02 to 0.17, suggesting greater sensitivity to model seed in that configuration. Conversely, removing feedback improves *GOSSIS* from 0.60 to 0.62 and *QSAR Biodegradation* from 0.72 to 0.74.

## 5.4 Sensitivity to the maximum number of feedbacks

We study the sensitivity of maximum number of feedbacks (**Supplementary Figure 2**) by varying it within {0,2,4,6,10,15,30}. Compared with the zero-feedback setting, macro-F1 improved at feedback budgets of 2, 4, 6, 10 and 15 samples per update and diminished at 30 samples.

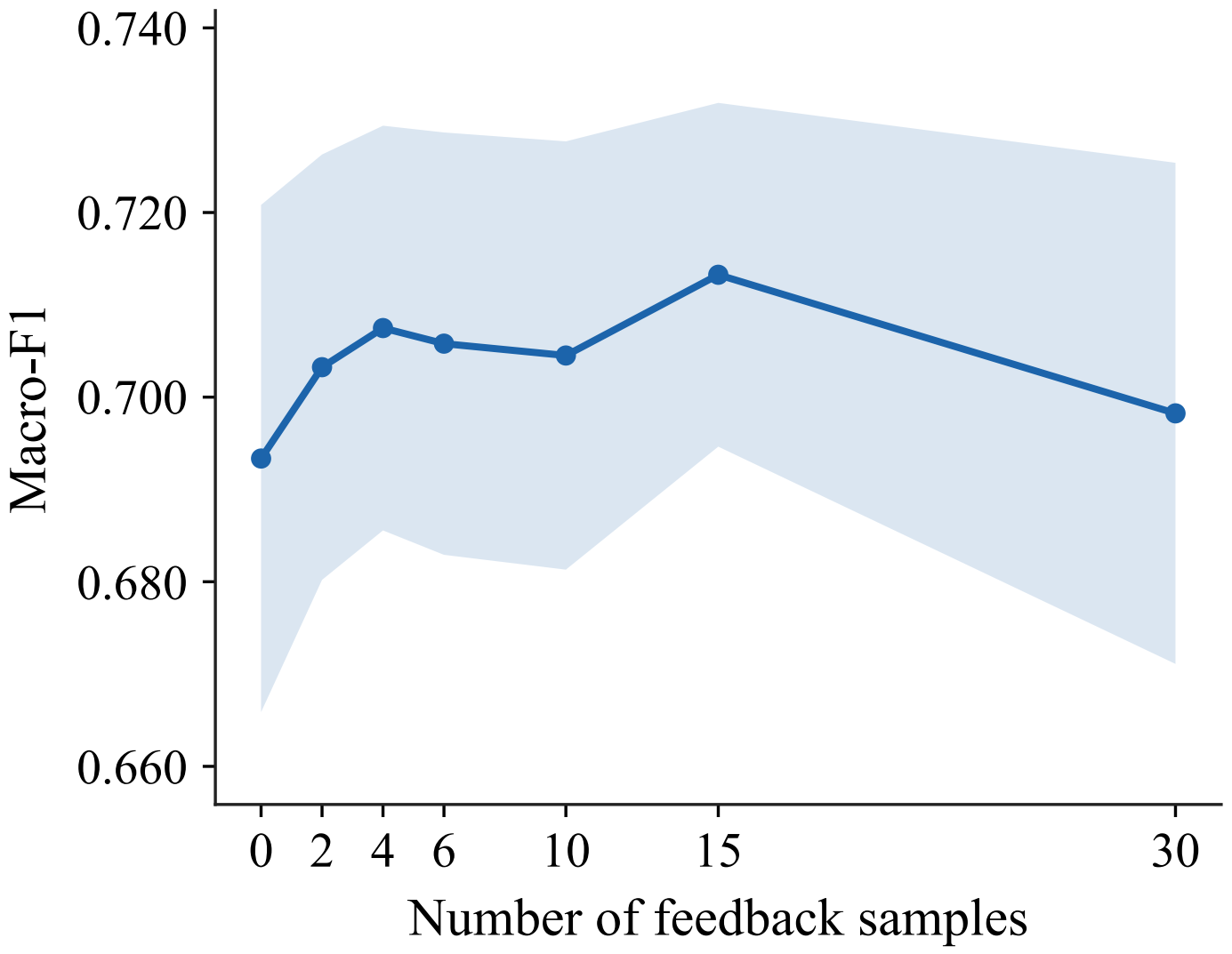

Supplementary Figure 2: **Sensitivity to the maximum number of feedbacks**.

**Supplementary Table 3**: Effect of differential evolution on MetaFit with development-set sizes of n = 60, 80, 100 and 140. We additionally evaluated performance at n = 140 to further prove that threshold interval optimization with DE benefits from a larger sample set.

| **Dataset (n = 60)** | **MetaFit w/ DE** | **MetaFit w/o DE** |
| --- | --- | --- |
| *Pima Indians Diabetes* | 0.67 ± 0.05 | **0.69 ± 0.03** |
| *Diabetes US* | 0.49 ± 0.01 | **0.50 ± 0.01** |
| *GOSSIS* | 0.58 ± 0.00 | **0.61 ± 0.07** |
| *Heart Statlog* | **0.81 ± 0.03** | 0.78 ± 0.01 |
| *ILPD* | 0.60 ± 0.01 | **0.61 ± 0.01** |
| *QSAR Biodegradation* | **0.71 ± 0.02** | 0.68 ± 0.01 |
| *SCRIPT-X2B8* | 0.60 ± 0.01 | **0.62 ± 0.00** |
| *Splice* | 0.88 ± 0.02 | **0.90 ± 0.02** |
| *WDBC* | **0.90 ± 0.01** | **0.90 ± 0.02** |
| Overall performance | 0.69 ± 0.02 | **0.70 ± 0.02** |

| **Dataset (n = 80)** | **MetaFit w/ DE** | **MetaFit w/o DE** |
| --- | --- | --- |
| *Pima Indians Diabetes* | 0.68 ± 0.01 | **0.70 ± 0.00** |
| *Diabetes US* | **0.53 ± 0.02** | 0.52 ± 0.02 |
| *GOSSIS* | 0.57 ± 0.01 | **0.61 ± 0.02** |
| *Heart Statlog* | **0.81 ± 0.01** | 0.79 ± 0.01 |
| *ILPD* | 0.60 ± 0.01 | **0.61 ± 0.01** |
| *QSAR Biodegradation* | 0.72 ± 0.01 | **0.74 ± 0.02** |
| *SCRIPT-X2B8* | 0.56 ± 0.02 | **0.58 ± 0.04** |
| *Splice* | 0.81 ± 0.07 | **0.87 ± 0.03** |
| *WDBC* | 0.90 ± 0.02 | **0.91 ± 0.00** |
| Overall performance | 0.69 ± 0.02 | **0.70 ± 0.02** |

| **Dataset (n = 100)** | **MetaFit w/ DE** | **MetaFit w/o DE** |
| --- | --- | --- |
| *Pima Indians Diabetes* | **0.71 ± 0.01** | 0.69 ± 0.02 |
| *Diabetes US* | **0.53 ± 0.02** | 0.51 ± 0.01 |
| *GOSSIS* | 0.59 ± 0.05 | **0.62 ± 0.03** |
| *Heart Statlog* | **0.77 ± 0.03** | 0.74 ± 0.04 |
| *ILPD* | 0.59 ± 0.02 | **0.62 ± 0.02** |
| *QSAR Biodegradation* | **0.73 ± 0.03** | 0.71 ± 0.04 |
| *SCRIPT-X2B8* | 0.59 ± 0.02 | **0.60 ± 0.01** |
| *Splice* | **0.89 ± 0.02** | 0.85 ± 0.02 |
| *WDBC* | **0.95 ± 0.01** | 0.93 ± 0.01 |
| Overall performance | **0.70 ± 0.02** | **0.70 ± 0.02** |

| **Dataset (n = 140)** | **MetaFit w/ DE** | **MetaFit w/o DE** |
| --- | --- | --- |
| *Pima Indians Diabetes* | **0.71 ± 0.00** | **0.71 ± 0.01** |
| *Diabetes US* | **0.53 ± 0.02** | 0.52 ± 0.02 |
| *GOSSIS* | **0.66 ± 0.02** | 0.65 ± 0.02 |
| *Heart Statlog* | **0.79 ± 0.04** | 0.77 ± 0.03 |
| *ILPD* | **0.61 ± 0.01** | 0.59 ± 0.02 |
| *QSAR Biodegradation* | **0.75 ± 0.01** | 0.73 ± 0.02 |
| *SCRIPT-X2B8* | **0.58 ± 0.02** | 0.56 ± 0.03 |
| *Splice* | **0.88 ± 0.02** | 0.87 ± 0.01 |
| *WDBC* | **0.92 ± 0.01** | 0.91 ± 0.01 |
| Overall performance | **0.72 ± 0.02** | 0.70 ± 0.02 |

**Supplementary Table 4:** Macro-F1 scores for the MetaFit ablation study. For each dataset, means and sample SDs across model seeds are calculated separately at each development-set size (n=60, 80, 100), then averaged across sizes with equal weight.

| **Dataset** | **MetaFit** | **w/o Feedback** | **w/o Metadata** | **w/o Metadata and Feedback** |
| --- | --- | --- | --- | --- |
| *Pima Indians Diabetes* | **0.70 ± 0.01** | 0.68 ± 0.03 | 0.64 ± 0.04 | 0.64 ± 0.02 |
| *Diabetes US* | **0.52 ± 0.02** | 0.51 ± 0.02 | 0.50 ± 0.01 | 0.50 ± 0.01 |
| *GOSSIS* | 0.60 ± 0.05 | **0.62 ± 0.02** | 0.58 ± 0.03 | 0.56 ± 0.02 |
| *Heart Statlog* | **0.78 ± 0.02** | 0.69 ± 0.17 | 0.74 ± 0.01 | 0.76 ± 0.03 |
| *ILPD* | **0.60 ± 0.01** | **0.60 ± 0.02** | 0.58 ± 0.02 | 0.56 ± 0.02 |
| *QSAR Biodegradation* | 0.72 ± 0.02 | **0.74 ± 0.02** | 0.69 ± 0.04 | 0.67 ± 0.04 |
| *SCRIPT-X2B8* | **0.59 ± 0.02** | **0.59 ± 0.02** | 0.54 ± 0.04 | 0.56 ± 0.04 |
| *Splice* | **0.89 ± 0.03** | 0.85 ± 0.02 | 0.63 ± 0.09 | 0.62 ± 0.12 |
| *WDBC* | **0.92 ± 0.01** | 0.90 ± 0.02 | 0.91 ± 0.01 | 0.91 ± 0.02 |
| Overall performance | **0.70 ± 0.02** | 0.69 ± 0.04 | 0.65 ± 0.03 | 0.64 ± 0.04 |

## 5.5 Candidate Selection

We found that the selected final models across the 3 seeds are much more stable when they are being selected by LLMs, and they achieved similar predictive performance (**Supplementary Figure 3**). This is because we instructed the LLM to consider both validation score and use its internal knowledge to pick a tree that is the most plausible. We hypothesize that metadata-informed candidate selection promotes structural consistency by favoring plausible feature relationships over small, potentially sample-specific differences in validation performance. This additional selection criterion may reduce variability in the final tree structures across random seeds.

MetaFit maintains a candidate pool for its proposed models at each update. In MetaFit, two strategies are available for choosing the final candidate from the pool: LLM selection and selection by maximum validation score. Following the structural-comparison approach of Weinberg and Last[1], we assessed tree similarity across three random seeds using tree edit distance computed with APTED[2-4]. We normalized the distance for tree size using

**Supplementary Table 5.** Mean normalized tree edit distance across 3 seeds. Bold indicates lower distance between trees generated with different model seeds, meaning higher similarity.

| **Dataset** | **LLM selection** | **Validation selection** |
| --- | --- | --- |
| *Pima Indians Diabetes* | **0.2612** | 0.3060 |
| *Diabetes US* | **0.3640** | 0.4992 |
| *GOSSIS* | **0.3295** | 0.4375 |
| *Heart Statlog* | **0.3342** | 0.3625 |
| *ILPD* | 0.4264 | **0.4139** |
| *QSAR Biodegradation* | 0.4147 | **0.3917** |
| *SCRIPT-X2B8* | **0.2957** | 0.3821 |
| *Splice* | **0.2947** | 0.3374 |
| *WDBC* | **0.2394** | 0.3233 |
| **Average** | **0.3289** | 0.3837 |

$$d_{\text{norm}}(T_s, T_t) = \frac{d(T_s, T_t)}{|T_s| + |T_t|},$$

where $d(T_s, T_t)$ is the minimum number of node insertions, deletions and relabellings, a measure of tree edit distance. $|\mathrm{T}|$ counts all nodes and leaves. A lower distance indicates greater similarity between trees. We normalized the edit distance by the combined number of nodes to account for differences in tree size, allowing structural differences to be compared on a relative scale.

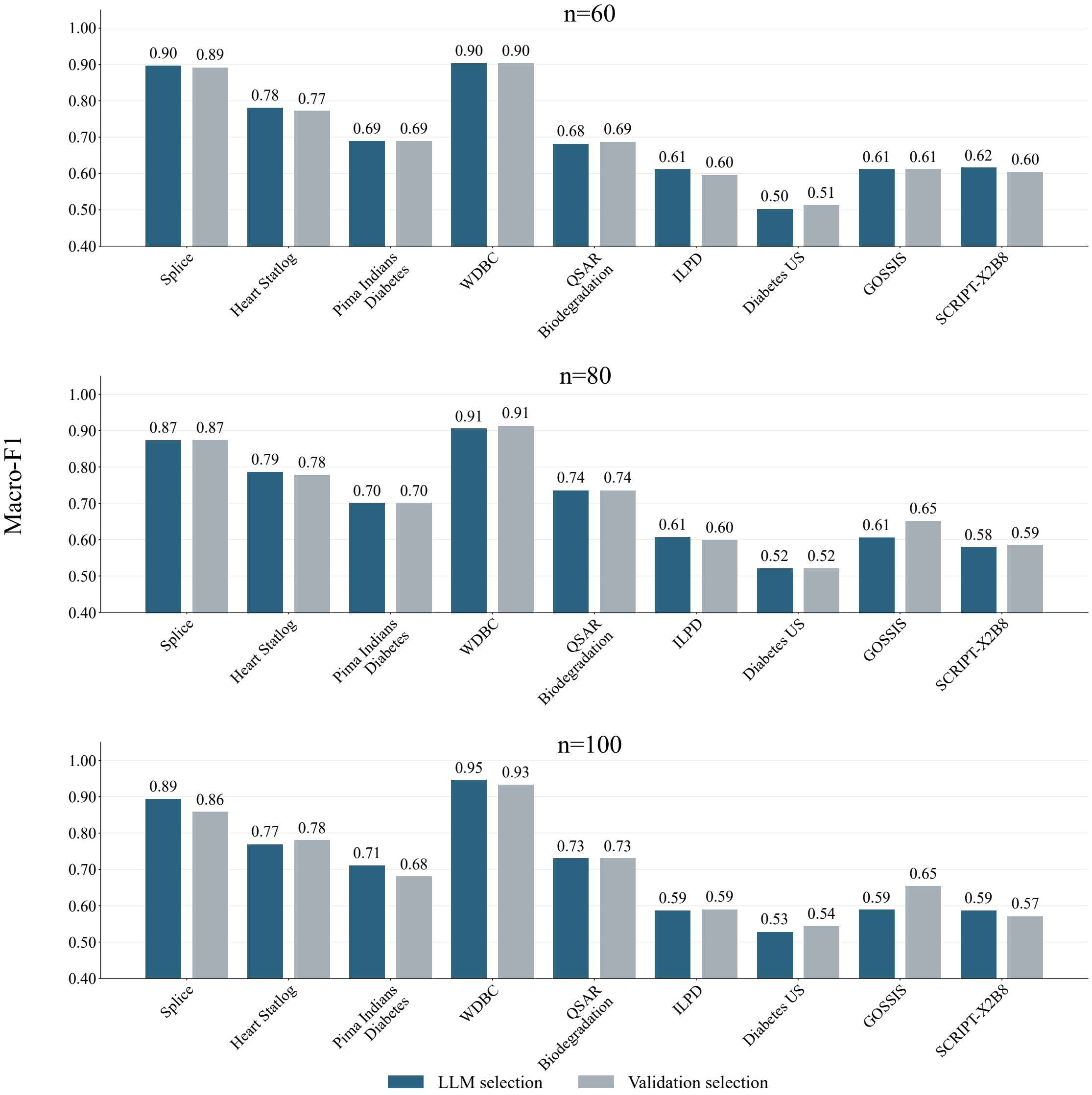

Supplementary Figure 3: **Overall performance between two selection strategies.**

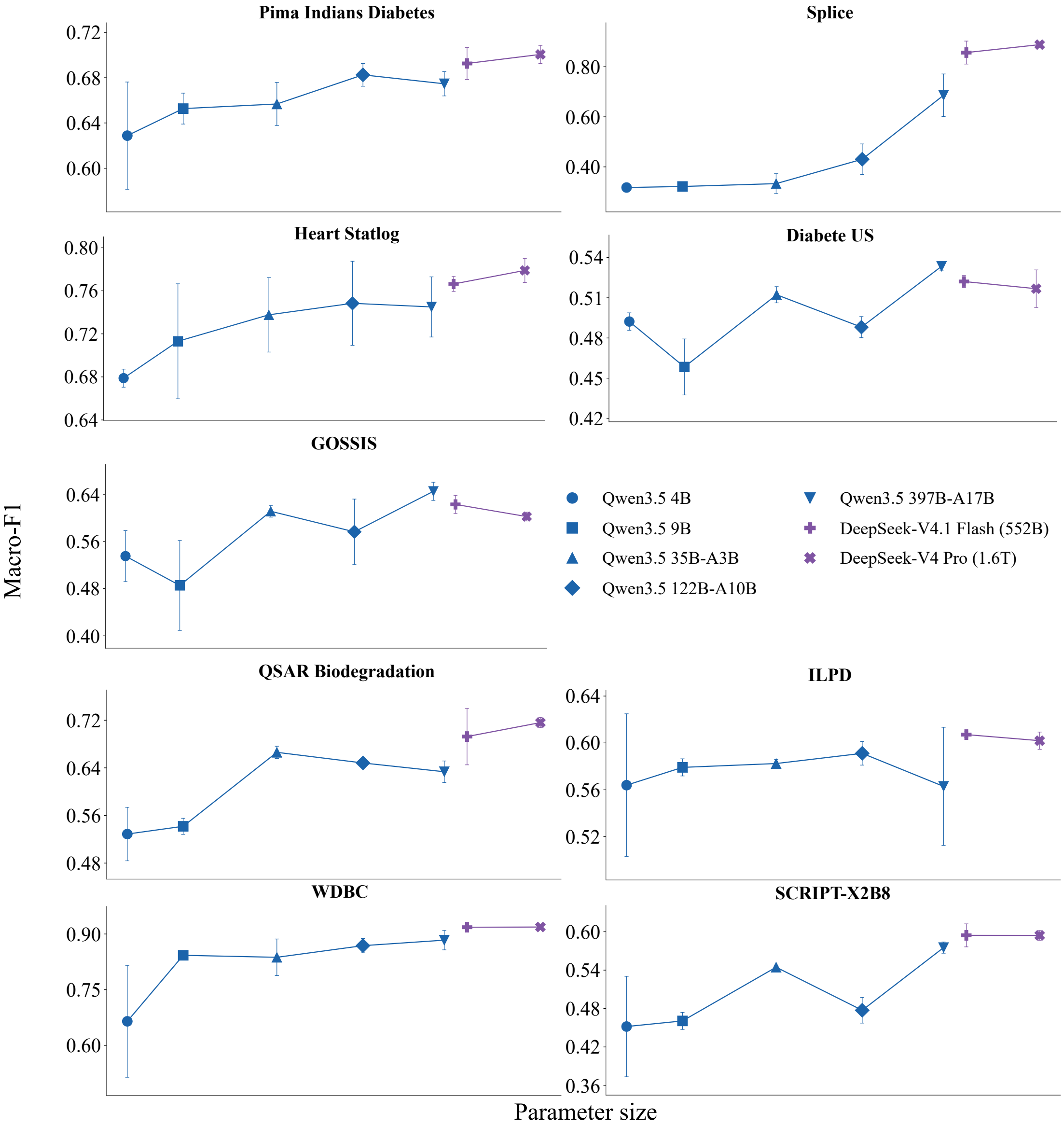

Supplementary Figure 4: **Scalability analysis**

## 5.6 Scalability

We evaluated seven models to study the relationship between performance and parameter size. Qwen3.5-4B and Qwen3.5-9B were run locally on a single NVIDIA RTX PRO 6000 GPU. With random sampling disabled, both models produced decision trees in the required format. When sampling was enabled at a temperature of 1.0, they failed to consistently satisfy the output-format requirements. The remaining models were accessed through APIs provided by the Bailian platform or by the DeepSeek’s official platform. All hyperparameters follow the values presented in **Section 1.3**. The results for each dataset are presented in **Supplementary Figure 4**. We used 3 development-set sizes: $n = 60$, $n = 80$ and $n = 100$, ran 3 seeds for each dataset, and averaged them to obtain a single score for each dataset.